\documentclass{article}
\usepackage{iclr2027_conference,times}

\iclrfinalcopy

\usepackage[utf8]{inputenc}
\usepackage[T1]{fontenc}
\usepackage{hyperref}
\usepackage{url}
\usepackage{booktabs}
\usepackage{amsfonts}
\usepackage{amsmath}
\usepackage{amssymb}
\usepackage{graphicx}
\usepackage{adjustbox}
\usepackage{nicefrac}
\usepackage{microtype}
\usepackage{xcolor}
\usepackage{placeins}

\usepackage{amsthm}
\newtheorem{theorem}{Theorem}
\newtheorem{corollary}{Corollary} 

\title{Interpretable Client Contribution Evaluation in Federated Learning via Partial Information Decomposition}

\author{%
  Bochen Zhao, Nils Hallerfelt, Giacomo Tarroni, Daniel Chicharro \\
  City St George's, University of London, UK \quad
  \texttt{Bochen.Zhao@citystgeorges.ac.uk}%
}

\hypersetup{
  pdfauthor={Bochen Zhao, Nils Hallerfelt, Giacomo Tarroni, Daniel Chicharro},
  pdftitle={Interpretable Client Contribution Evaluation in Federated Learning via Partial Information Decomposition},
  pdfsubject={},
  pdfkeywords={}
}

\begin{document}

\maketitle
\lhead{Accepted at ICLR 2027}

\begin{abstract}
In federated learning (FL), multiple clients collaboratively train a shared model without sharing their raw data. Understanding how much each client contributes to the global model is central to fair incentive design, principled client selection, and the detection of unreliable or harmful participants. Yet client contribution is typically summarised by a single scalar utility, which conflates fundamentally different sources of value: information that is unique to a client, information that is duplicated elsewhere in the federation, and information that emerges only when several clients are combined. We propose \textbf{FedPID}, an information-theoretic framework for client contribution evaluation based on Partial Information Decomposition (PID), characterising each client's value in terms of these three components rather than a single number. FedPID builds class-conditioned PIDs for each client from predictions on a shared server-side validation set, producing round-wise profiles of unique, redundant, and synergistic information that can be inspected directly as a diagnostic, used to compare clients, or converted into contribution-guided aggregation weights. Across heterogeneous client settings on CIFAR-10, Fed-ISIC, and ImageNet-100, FedPID recovers expected contribution orderings from first-round profiles, identifies specialist clients’ class-specific contributions that scalar methods do not capture, and separates useful clients from noisy ones. As one downstream use, PID-derived aggregation weights improve performance in noisy-client settings compared with baselines. FedPID thus reframes client contribution as an informational composition rather than a single opaque score, providing both an interpretable diagnostic and a control signal for aggregation.
\end{abstract}

\section{Introduction}
Federated learning (FL) enables multiple clients to train a shared model without centralising their raw data \citep{pmlr-v54-mcmahan17a}. This paradigm is attractive in settings where data are naturally decentralised or sensitive. In any such collaboration, a basic question quickly arises: how much does each participant actually contribute to the shared model? Answering this question is fundamental: the lack of robust contribution evaluation methods is itself a barrier to the widespread adoption of FL, especially in high-stakes domains such as healthcare and finance \citep{10203884}. In practice, contribution evaluation underpins incentive design and fair compensation \citep{9155318, 10092870, yu_fairness-aware_2020, shi_fedfaim_2024}, client selection and scheduling \citep{ding2022efficient, pmlr-v151-jee-cho22a, huang2023maverick}, contribution-aware aggregation in domain applications \citep{liu2022contribution}, and the detection of harmful or free-riding participants whose updates should not dominate the global model \citep{pmlr-v130-fraboni21a, lin2019freeridersfederatedlearningattacks, Wan_2022}.

Assessing contribution in FL is difficult because a client's value depends on what the rest of the federation provides. It may appear unimportant when its information is largely duplicated elsewhere or be underrated when its value only emerges when combined with others. Capturing this interdependence is therefore central to contribution in FL \citep{liu_gtg-shapley_2022, song_profit_2019}.

Most existing contribution-estimation methods collapse each client's contribution to a single scalar \citep{liu_gtg-shapley_2022, wang_measure_2019, yan_fedcm_2021, zhao_efficient_2021}. Shapley value \citep{ghorbani2019data, pmlr-v89-jia19a, shapley1953value, SOTA_Simina_2010, Wang2020}, leave-one-out scores \citep{wang_measure_2019}, gradient-based contribution proxies \citep{10203884}, and attention-style contribution weights \citep{yan_fedcm_2021} all provide useful summaries, but do not distinguish unique, redundant, and synergistic information. As a result, they may not only hide the structure of client contribution but also misestimate the client's total value. This limitation is especially important under heterogeneous federated settings, where unique, overlapping, complementary, and noisy client updates coexist, and where clients holding distinctive but minority signal can be failed to capture by scalar contribution metrics \citep{huang2023maverick, 10621438}.

In this paper, we introduce an information-theoretic view of federated contribution evaluation based on Partial Information Decomposition (PID) \citep{bertschinger_quantifying_2014, williams_nonnegative_2010}. PID decomposes predictive information into unique, redundant, and synergistic components, making it a natural tool for characterising how clients contribute to a global learning objective. Building on this decomposition, we propose FedPID, a framework that computes per-client PID profiles from server-side evaluations, either at selected rounds or accumulated across training. The resulting profiles can be inspected directly as a contribution diagnostic, used to compare clients on interpretable axes, or, as one downstream application, mapped to aggregation weights that steer the global update. In all cases, contribution measurement is kept inside the training loop and exposed as an interpretable profile rather than being reduced to a purely post-hoc scalar score.

Our contributions are as follows:
\begin{itemize}
\item We formulate client contribution evaluation in FL through Partial Information Decomposition, yielding per-client profiles that support better assessment of total client value through unique, redundant, and synergistic information rather than a single scalar score.
\item We show that the decomposition can also be inspected at the level of individual class outcomes, revealing how unique, redundant, and synergistic information are distributed for each class rather than only on average across classes.
\item As one downstream application, we map PID profiles to aggregation weights, allowing the same decomposition to act as both a diagnostic and a control signal during training.
\item Across heterogeneous FL scenarios on CIFAR-10, Fed-ISIC, and ImageNet-100, we show that PID profiles recover expected contribution orderings from the first round, surface specialist clients that scalar baselines do not capture, and downweight noisy clients more decisively than competing methods.
\end{itemize}

\section{Related Work}
\subsection{Client Contribution Evaluation in Federated Learning}
Evaluating client contribution in FL has attracted sustained interest across incentive design \citep{Lyu2020, yu_fairness-aware_2020, yu_sustainable_2020, zhan_learning-based_2020}, auditing \citep{Xue2020TowardUT, 10.5555/3305381.3305576}, and robust participation \citep{pmlr-v130-fraboni21a, Han_Zhang_2020, lin2019freeridersfederatedlearningattacks, Wan_2022}. The dominant line of work adopts the Shapley value from cooperative game theory and treats each client as a player whose contribution is its average marginal utility across coalitions. This offers a principled fairness interpretation, but exact computation becomes impractical as the number of clients grows. A large body of follow-up work targets the resulting computational cost, approximating Shapley-style procedures through gradient-based coalition reconstruction \citep{Wei2020}, reconstruction with guided truncation \citep{liu_gtg-shapley_2022}, estimation from logged client updates \citep{wang_efficient_2022}, lightweight proxy estimators \citep{guo_lcefl_2025, 11416451}, and single-round approximations \citep{NEURIPS2023_14a812fa}. A parallel line revises scoring rules for data heterogeneity \citep{strauss_evaluate_2021, guo_fair_2024, 10621438}, partial participation \citep{ghosh:hal-04615711}, and robust client assessment from local updates in Byzantine settings \citep{10901033}.

Other approaches replace coalition reasoning with simpler proxies. Leave-one-out methods \citep{wang_measure_2019} estimate contribution through performance degradation after removing a client. Gradient-similarity methods \citep{10203884} compare a client's update against a reference direction, while attention-style methods \citep{yan_fedcm_2021} and reputation-aware schemes \citep{Lyu2020, zhang_incentive_2021} derive client-specific weights from observed contribution or reliability signals. These estimators are cheaper and easier to integrate into large training pipelines, but, like Shapley-style methods, they ultimately collapse each client's contribution to a single score.

Some methods use scalar contribution estimates for adaptive aggregation or personalisation. ShapFed \citep{10.24963/ijcai.2024/554} estimates overall and class-conditioned contributions and converts them into fairer aggregation and personalisation weights. Likewise, FedCon \citep{gao_fedcon_2025} couples contribution estimation with adaptive aggregation. FedTrans \citep{yang2024fedtrans} estimates client utility from model parameters and performance on auxiliary data to guide robust selection, while Oort \citep{lai2021oort} uses data utility and device speed to guide participant selection. Our method, FedPID, also produces aggregation weights, but from an explicit decomposition into unique, redundant, and synergistic components rather than a single scalar utility, serving as a contribution diagnostic in its own right.

Existing methods share the same structural limitation: they quantify total usefulness, but not its informational composition. They do not reveal whether a client's value comes from distinctive information, information duplicated elsewhere in the federation, or information that only becomes useful jointly with other clients. This distinction is particularly important under non-IID heterogeneity, where specialist clients can be undervalued by scalar metrics \citep{huang2023maverick, 10621438}.

\subsection{Partial Information Decomposition in Machine Learning}
Partial Information Decomposition refines mutual-information analysis in multi-source settings by separating predictive information into unique, redundant, and synergistic components \citep{bertschinger_quantifying_2014, williams_nonnegative_2010, Griffith2014, harder2013bivariate, 10619369, PhysRevE.103.032149}. Because redundancy can be defined in different ways, PID is best viewed as a general framework rather than a single unique decomposition. Recent machine learning work has used PID to analyse knowledge distillation \citep{Dissanayake2024QuantifyingKD}, interpretability in diffusion models \citep{10.5555/3737916.3737982, kong2024interpretable}, and fairness trade-offs in FL (where \citet{hamman2024demystifying} characterised tensions between local and global fairness rather than evaluating client contribution). In parallel, methodological advances by \citet{e23070922} have made PID-related quantities more tractable in higher-dimensional settings.

To our knowledge, PID has not been used as the organising framework for client contribution evaluation in FL. Yet, it constitutes a natural fit for the gap left by scalar valuation methods: PID can expose redundancy among similar clients, uniqueness in clients carrying distinctive signal, and synergy when value emerges only jointly. This decomposition is the conceptual basis of FedPID.

\section{Preliminaries}
\subsection{Federated Learning Setup}
We consider a federated classification problem with $K$ clients. Client $k$ holds a private local dataset $\mathcal{D}_k = \{(x_{k,i}, y_{k,i})\}_{i=1}^{n_k}$ of size $n_k$, and $\theta \in \mathbb{R}^d$ denotes the model parameters. Training proceeds in rounds. At round $t$, the server selects a subset of clients $\mathcal{S}^{(t)} \subseteq \{1,\dots,K\}$, broadcasts the current global model $\theta^{(t)}$, and receives locally updated parameters $\theta_k^{(t+1)}$ from each participating client $k \in \mathcal{S}^{(t)}$. Standard dataset-size-weighted aggregation \citep{pmlr-v54-mcmahan17a} takes the form
\begin{equation}
    \theta^{(t+1)}
    =
    \sum_{k \in \mathcal{S}^{(t)}}
    \frac{n_k}{\sum_{\ell \in \mathcal{S}^{(t)}} n_\ell}\,
    \theta_k^{(t+1)}.
\end{equation}
This rule depends only on sample counts and therefore does not distinguish between clients that contribute distinctive predictive information and clients whose signal is largely duplicated or unreliable. To evaluate client contributions, the server additionally maintains a shared validation set $\mathcal{D}_{\mathrm{val}} = \{(x_j, y_j)\}_{j=1}^{N_{\mathrm{val}}}$. This follows the common server-validation protocol used by validation-based FL aggregation methods \citep{11416451, wen2025highlygeneralized}; the holdout set is used for contribution evaluation, is never shared with clients, and is disjoint from the final test set. After round $t$, the server evaluates each uploaded client model on $\mathcal{D}_{\mathrm{val}}$ and records its predictive probabilities. For client $k \in \mathcal{S}^{(t)}$, sample $x_j$, and class $c \in \{0,\dots,C-1\}$, we write
\begin{equation}
    p_{k,j,c}^{(t)}
    :=
    \frac{\exp(f_c(x_j;\theta_k^{(t+1)}))}
    {\sum_{c'=0}^{C-1} \exp(f_{c'}(x_j;\theta_k^{(t+1)}))},
    \qquad
    \mathbf{p}_{k,j}^{(t)}
    :=
    \bigl[p_{k,j,0}^{(t)}, \dots, p_{k,j,C-1}^{(t)}\bigr],
\end{equation}
where $f_c(x_j;\theta_k^{(t+1)})$ denotes the logit for class $c$. When needed, the corresponding hard prediction is
$\hat{y}_{k,j}^{(t)} := \arg\max_{c} p_{k,j,c}^{(t)}$.

\subsection{Partial Information Decomposition}
For a target $S$ and two sources $R_1$ and $R_2$, PID decomposes the joint information as
\begin{equation}
    I(S;R_1,R_2)
    =
    \mathrm{Unq}(S;R_1)
    + \mathrm{Unq}(S;R_2)
    + \mathrm{Rdn}(S;R_1,R_2)
    + \mathrm{Syn}(S;R_1,R_2).
\end{equation}
Here, $\mathrm{Unq}(S;R_1)$ and $\mathrm{Unq}(S;R_2)$ denote information about the target available only from one source, $\mathrm{Rdn}(S;R_1,R_2)$ denotes information shared by both sources, and $\mathrm{Syn}(S;R_1,R_2)$ denotes information available only when the sources are considered jointly. For multiple sources, the PID lattice grows combinatorially and includes terms for information redundant among some sources, unique to others, or synergistic within particular source collections. For interpretability and computational efficiency, we use the two-source Williams--Beer PID with the $I_{\min}$ redundancy function \citep{williams_nonnegative_2010}; Appendix~\ref{app:additional_PID_info} provides additional PID definitions, class-wise diagnostics, and estimator comparisons supporting this choice. In the method below, the target is derived from the ground-truth label, and the two sources are constructed from the predictive output of one client and a tuple-valued representation of the remaining clients.

\section{Method}
Without a specified evaluation criterion, there is no single ground-truth score for client contribution. Shapley-value-based methods~\citep{shapley1953value, ghorbani2019data, liu_gtg-shapley_2022} and leave-one-out~\citep{wang_measure_2019} baselines measure marginal changes in accuracy, while gradient cosine similarity~\citep{10203884} measures alignment with the aggregated update. FedPID measures the predictive information a client provides about each class relative to its participating peers.

To build a client contribution profile, FedPID constructs a class-conditioned two-source PID estimator over predictions on the shared validation set. For each evaluated client $k$, the first source is the predictive state of client $k$, and the second source is an ordered tuple-valued representation of the remaining participating clients. To preserve the structure of soft predictions while retaining a discrete PID estimator, we discretise softmax probabilities into bins. We estimate PID separately for each class before aggregating across classes. The resulting per-client profiles are the primary output of FedPID: they can be inspected directly as a contribution diagnostic or, as a downstream use case, mapped to contribution-guided aggregation weights that determine the global update.

\subsection{Class-Conditioned Soft-Probability Tuple PID}
Let $\mathcal{S}^{(t)}$ denote the participating clients and let $\mathcal{D}_{\mathrm{val}} = \{(x_j,y_j)\}_{j=1}^{N_{\mathrm{val}}}$ be the shared server-side validation set at round $t$. Under this two-source reduction, before preprocessing, the PID tuple for evaluating client $k$ on sample $x_j$ is $\left(\mathbf{p}_{k,j}^{(t)},\, \left(\mathbf{p}_{\ell,j}^{(t)}\right)_{\ell \in \mathcal{S}^{(t)} \setminus \{k\}},\, y_j\right)$, which contains the current client (first source), the tuple of the remaining clients (second source), and the true label (target). The second source contains $(|\mathcal{S}^{(t)}|-1)C$ continuous probability coordinates per validation sample, which makes reliable empirical distribution estimation difficult on a finite validation set. FedPID therefore preprocesses the predictive states before PID estimation.

Let $M \geq 1$ denote the number of interior bin edges. For chosen edges $\eta_1 < \cdots < \eta_M$ in $(0,1)$, define $\eta_0=0$, $\eta_{M+1}=1$, and $\mathcal{B}:=(\eta_0,\eta_1,\dots,\eta_{M+1})$, yielding $M+1$ probability bins. The binning map $b_{\mathcal{B}} : [0,1] \to \{0,\dots,M\}$ assigns each probability to the index of its bin. We apply this map coordinate-wise to the softmax outputs. For client $k$, sample $x_j$, and class $c$, the binned predictive coordinate is $z_{k,j,c}^{(t)} := b_{\mathcal{B}}\!\left(p_{k,j,c}^{(t)}\right)$. This preprocessing changes each softmax coordinate from a continuous value to a finite symbol in $\{0,\dots,M\}$. This discretisation controls a sample-efficiency trade-off: coarser bins give denser empirical distributions but remove confidence detail, while finer bins preserve more predictive structure at the cost of sparser joint distributions. We therefore treat the bin count as an estimator choice and evaluate its sensitivity in Appendix~\ref{app:pid-hyperparameter-tuning}.

For each class $c \in \{0,\dots,C-1\}$, FedPID measures class-conditioned information by processing the true validation label into the one-vs-rest target $y_j^{(c)} := \mathbf{1}[y_j = c]$. This aligns the target with the binned source coordinate: $z_{k,j,c}^{(t)}$ represents client $k$'s confidence in class $c$, so the corresponding target is the binary event that the true label is class $c$. The reduction is statistically useful as well, since a multiclass target makes PID estimation noisier on a finite validation set. The class-conditioned PID then pairs this target with the binned source coordinate $z_{k,j,c}^{(t)}$, so that source and target both describe the one-vs-rest question: client $k$'s confidence about class $c$ predicting whether the true label is class $c$. Equivalently, we write $\mathbf{z}_{-k,j,c}^{(t)}$ for the ordered tuple containing $z_{\ell,j,c}^{(t)}$ for all other participating clients $\ell \in \mathcal{S}^{(t)} \setminus \{k\}$. Thus the empirical PID for class $c$ is estimated from $\left(z_{k,j,c}^{(t)}, \mathbf{z}_{-k,j,c}^{(t)}, y_j^{(c)}\right)$.

For client $k$ and class $c$, we estimate the empirical joint distribution
\begin{equation}
    \hat{P}_{k,c}^{(t)}(a,\mathbf{b},u)
    =
    \frac{1}{N_{\mathrm{val}}}
    \sum_{j=1}^{N_{\mathrm{val}}}
    \mathbf{1}\!\left[
        z_{k,j,c}^{(t)} = a,\,
        \mathbf{z}_{-k,j,c}^{(t)} = \mathbf{b},\,
        y_j^{(c)} = u
    \right].
\end{equation}
Let $Z_k^{(c)}$, $Z_{-k}^{(c)}$, and $Y^{(c)}$ denote the discrete random variables induced by this empirical distribution. Applying the two-source PID yields
\begin{equation}
    I\!\left(Y^{(c)}; Z_k^{(c)}, Z_{-k}^{(c)}\right)
    =
    \mathrm{Unq}_{k,c}^{(t)}
    + \mathrm{Unq}_{-k,c}^{(t)}
    + \mathrm{Rdn}_{k,c}^{(t)}
    + \mathrm{Syn}_{k,c}^{(t)},
\end{equation}
where $\mathrm{Unq}_{k,c}^{(t)}$ is the information about class $c$ uniquely provided by client $k$, $\mathrm{Unq}_{-k,c}^{(t)}$ is the information uniquely provided by the tuple-valued source, $\mathrm{Rdn}_{k,c}^{(t)}$ is redundant information, and $\mathrm{Syn}_{k,c}^{(t)}$ is synergistic information. We retain $\mathrm{Unq}_{k,c}^{(t)}$, $\mathrm{Rdn}_{k,c}^{(t)}$, and $\mathrm{Syn}_{k,c}^{(t)}$ as the client-centred quantities, omitting only $\mathrm{Unq}_{-k,c}^{(t)}$ because it describes information attributable exclusively to the peer set.

For each client $k$, the two-source construction evaluates its informational contribution relative to the participating peers collectively. The ordered tuple preserves their joint binned predictive state, with synergy measured between the client being evaluated and the peer set rather than localised to arbitrary peer subsets. This choice distinguishes what the client contributes uniquely, shares with its peers, and provides only jointly with them. In the Williams--Beer lattice, two, three, four, and five sources yield 4, 18, 166, and 7{,}579 PID atoms, respectively \citep{williams_nonnegative_2010}. Three sources already include mixed terms such as $\{1\}\{23\}$, information available from source~1 alone and also from sources~2 and~3 jointly, and $\{12\}\{13\}\{23\}$, redundancy shared among pairwise source groups (see Appendix~\ref{ReviewPID}). These atoms do not map directly to a single client's contribution. Using them for client scoring therefore requires additional choices about which atoms to retain, discard, allocate or group, and how to weight them. With our three retained bivariate components, fixing the unique-information coefficient to one leaves only the redundancy and synergy coefficients to tune for contribution-guided aggregation (Section~\ref{subsec:pid-profile-aggregation}).

Replacing the binned class probabilities with argmax labels and omitting one-vs-rest target binarisation reduces the construction to a hard-label tuple PID. This discards the within-class confidence structure that distinguishes clients of similar accuracy; Appendix~\ref{app:hard-label-tuple} illustrates how using hard labels alone fails to localise specialist information. We also compare soft and hard label predictions while keeping the one-vs-rest target fixed (Table~\ref{tab:matched-soft-hard}).

\subsection{From Class-Conditioned PID to Whole-Client Profiles}
The class-conditioned decompositions above yield one PID per class. To obtain a single round-wise profile for client $k$, we aggregate these class-level terms using the empirical class prior on the shared server-side validation set
$\pi_c
    :=
    \frac{1}{N_{\mathrm{val}}}
    \sum_{j=1}^{N_{\mathrm{val}}} \mathbf{1}[y_j = c]
$. We then define the whole-client PID tuple,
\begin{equation}
    \bigl(\mathrm{Unq}_k^{(t)}, \mathrm{Unq}_{-k}^{(t)}, \mathrm{Rdn}_k^{(t)}, \mathrm{Syn}_k^{(t)}\bigr)
    =
    \sum_{c=0}^{C-1}
    \pi_c
    \bigl(\mathrm{Unq}_{k,c}^{(t)}, \mathrm{Unq}_{-k,c}^{(t)}, \mathrm{Rdn}_{k,c}^{(t)}, \mathrm{Syn}_{k,c}^{(t)}\bigr).
\end{equation}
The resulting client-centred profile \(\phi_k^{(t)} := (\mathrm{Unq}_k^{(t)}, \mathrm{Rdn}_k^{(t)}, \mathrm{Syn}_k^{(t)})\) summarises client \(k\)'s unique, redundant, and synergistic information at round \(t\). We exclude \(\mathrm{Unq}_{-k}^{(t)}\) because it is attributable exclusively to the peer set. The summary $\phi_k^{(t)}$ can be compared across clients and across rounds, while the class-conditioned structure can still be accessed for inspection.

\subsection{From PID Profiles to Contribution-Guided Aggregation}\label{subsec:pid-profile-aggregation}
The PID profile assigns each client an interpretable, multi-axis description of what it contributes to the target. A natural downstream use is to weight the contribution of each client during aggregation: if a client carries informative predictive signal not already available from the rest of the federation, its update should weigh more heavily in the global model than that of a client whose signal is redundant, noisy, or absent. To convert the per-client profile into a scalar that can drive such contribution-guided aggregation, we define the round-wise client score $s_k^{(t)} = \alpha \mathrm{Unq}_k^{(t)} + \beta \mathrm{Rdn}_k^{(t)} + \gamma \mathrm{Syn}_k^{(t)}$,
where $\alpha$, $\beta$, and $\gamma$ control the relative importance of unique, redundant, and synergistic information.

Because client profiles may change over time, FedPID maintains an accumulated score $A_k^{(t)}$ for each client across PID measurement rounds. On a PID measurement round, FedPID updates $A_k^{(t)} \leftarrow A_k^{(t-1)} + s_k^{(t)}$ for each participating client $k\in\mathcal{S}^{(t)}$; non-participating clients keep their previous score. At aggregation, the server normalises $A_k^{(t)}$ over the clients participating in that round ($\mathcal{S}^{(t)}$) to obtain weights $w_k^{(t)}$, which are used to average the uploaded client parameters (see more in Appendix~\ref{app:implementation-details}). Thus, FedPID can be applied under partial participation: at each round, the tuple source, client scores, and aggregation weights are all computed using only the current participant set.

\subsection{Practical Protocol}\label{subsec:practical-protocol}
PID need not be evaluated at every communication round: between measurements, the server reuses the latest accumulated scores for aggregation. This reduces computation while keeping the diagnostic profile \(\phi_k^{(t)}\) separate from the aggregation weight \(w_k^{(t)}\). We use three schedules: FedPID$_F$ computes each client's contribution score when it first participates in the federation and reuses this score in subsequent rounds, FedPID$_L$ reports the last-round PID profile for diagnostic comparison, and FedPID$_R$ recomputes PID every round and accumulates the resulting scores. In order to compare with scalar contribution baselines, we combine the PID terms using fixed $(\alpha,\beta,\gamma)=(1,0.15,0.15)$ to favour unique information. For aggregation, we select $(\alpha,\beta,\gamma)$ by validation performance in Appendix~\ref{app:pid-hyperparameter-tuning}.

\section{Experiments}
We evaluate FedPID along three axes: whether PID profiles characterise client value in interpretable terms, whether the resulting scalar scores agree with or improve upon standard contribution baselines, and whether PID-guided aggregation improves performance across heterogeneous client settings.

\subsection{Experimental Setup}\label{subsec:experimental-setup}
\noindent\textbf{Datasets and Implementation Details.}
Experiments use CIFAR-10 \citep{krizhevsky2009learning}, Fed-ISIC \citep{NEURIPS2022_232eee8e}, and ImageNet-100 \citep{5206848}. CIFAR-10 and Fed-ISIC are reported in the main text; ImageNet-100 is used only for first-round diagnostics in Appendix~\ref{app:additional_exp_results}, alongside additional CIFAR-10 contribution results and scalability/robustness analyses. Implementation details are provided in Appendix~\ref{app:implementation-details}. The main-text experiments use full client participation to isolate contribution-evaluation behaviour. Appendix~\ref{app:larger-pools} extends evaluation to larger client pools. We reserve a clean 30\% class-stratified split of the official test set as $\mathcal{D}_{\mathrm{val}}$ for contribution evaluation and hyperparameter selection, and use the remaining samples for final evaluation. Validation-set stress tests are reported in Appendix~\ref{app:validation-stress}. For contribution evaluation, unless otherwise stated, we set $M=3$ interior bin edges, yielding four probability bins, and use $(\alpha,\beta,\gamma)=(1,0.15,0.15)$ from Section~\ref{subsec:practical-protocol}. Bin-count and coefficient tuning for aggregation are reported in Appendix~\ref{app:pid-hyperparameter-tuning}.

\noindent\textbf{Dataset Design.}
On CIFAR-10, we consider IID, quantity-skew, noisy-client, and non-IID settings. For noisy-client experiments, client~1 remains clean and clients $k=2,\ldots,5$ receive progressively stronger Gaussian feature noise, label flips, or both (see Appendix~\ref{app:implementation-details} for exact corruption levels). The non-IID setting consists of a specialist client~1 (receiving only samples from classes~0-1) and four other clients with overlapping support (sharing classes~2--9). This tests whether contribution methods recognise unique class support rather than only global utility. We also evaluate free-rider (a client not performing local training) and data-inflation (a client reusing its local samples) settings. Full details for all the above are in Appendix~\ref{app:exp-setup}. On Fed-ISIC, we evaluate the clean benchmark and two targeted corruption variants (Gaussian feature noise or random label flips) affecting only the largest centre.

\noindent\textbf{Compared Methods.}
For contribution evaluation, we compare FedPID with exact Shapley value (SV), leave-one-out (LOO) \citep{wang_measure_2019}, GTG-Shapley (GTG) \citep{liu_gtg-shapley_2022}, and gradient-cosine similarity (GCS: cosine similarity between each client update and the aggregated update), reporting the FedPID$_F$ and FedPID$_L$ variants. For aggregation, we compare FedPID$_F$ and FedPID$_R$ against FedAvg \citep{pmlr-v54-mcmahan17a}, FedProx \citep{li2020federated}, Trimmed Mean \citep{yin2018byzantine}, Coordinate-wise Median \citep{yin2018byzantine}, Krum \citep{blanchard2017machine}, and validation-based weighting using accuracy or loss on $\mathcal{D}_{\mathrm{val}}$. Balanced-accuracy weighting is reported separately for class-imbalanced validation in Appendix~\ref{app:validation-aggregation}.

\begin{figure}[!t]
    \centering
    \includegraphics[width=0.862\textwidth]{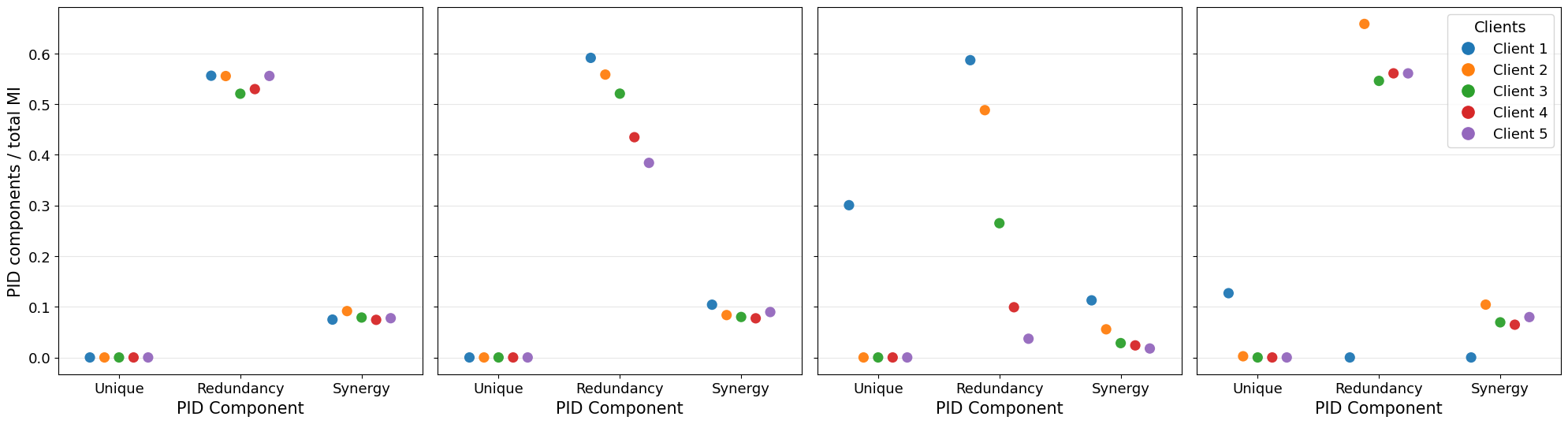}
    \caption{Normalised PID components at the first round across settings on CIFAR-10.}
    \label{fig:pid_diagnostic}
\end{figure}

\begin{figure}[!t]
    \centering
    \includegraphics[width=0.862\textwidth]{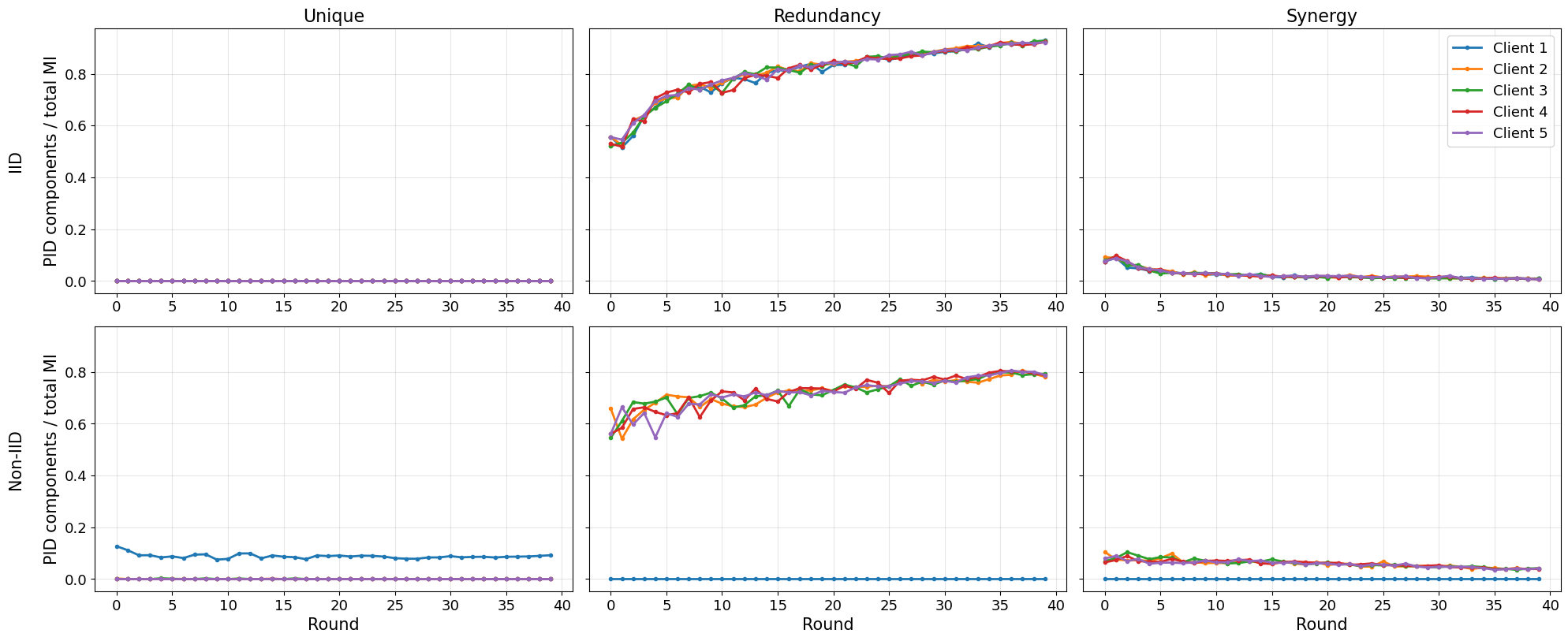}
    \caption{Normalised PID components across both IID and non-IID settings on CIFAR-10.}
    \label{fig:CIFAR-10_iid_non-iid_over_rounds}
\end{figure}

\begin{figure}[!t]
    \centering
    \includegraphics[width=0.862\textwidth]{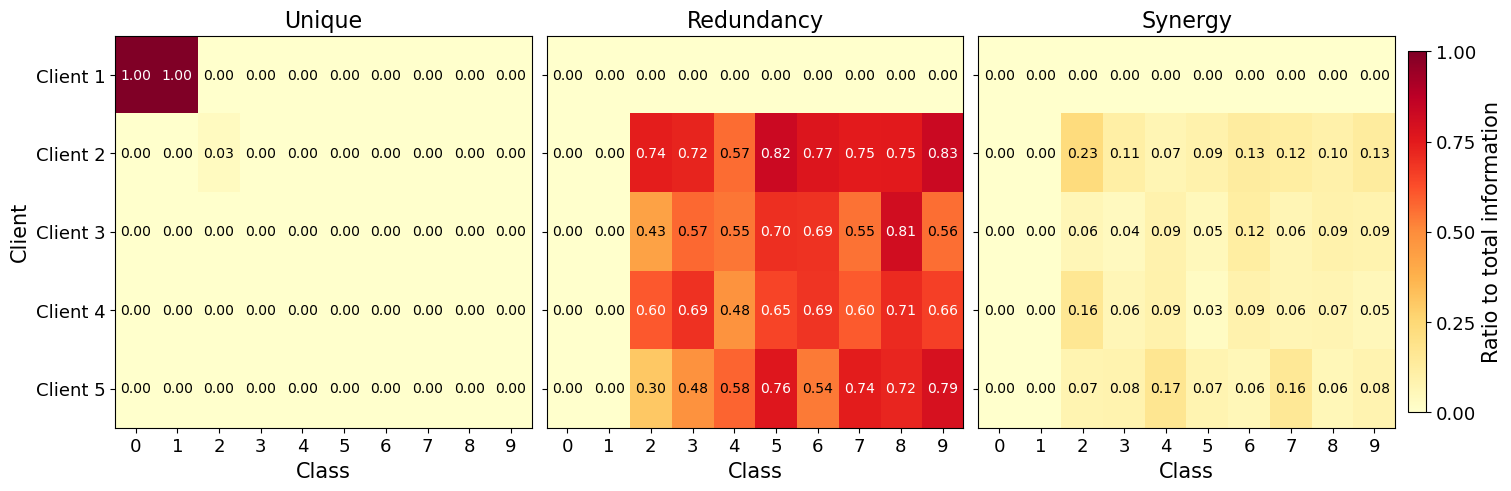}
    \caption{Class-wise normalised PID components for non-IID setting on CIFAR-10 at the first round.}
    \label{fig:non-IID_heatmap}
\end{figure}

\subsection{PID as a Diagnostic for FL}\label{subsec:PID_as_diagnostic}
\noindent\textbf{PID Profiles.}
Figure~\ref{fig:pid_diagnostic} shows each client’s normalised first-round PID components across four CIFAR-10 settings, while Figure~\ref{fig:CIFAR-10_iid_non-iid_over_rounds} tracks how the same components evolve across all rounds in IID and non-IID settings. These profiles are computed directly from the PID decomposition and therefore do not depend on the aggregation coefficients. Differences between clients' PID profiles are already visible in the first round under heterogeneity. Thus, FedPID$_F$ is the natural choice for early contribution evaluation before aggregation smooths client differences, while FedPID$_L$ is more appropriate for a post-training diagnostic of the final client models.

Under IID settings, all clients exhibit nearly identical profiles: unique information remains zero, while redundancy increases and synergy decreases over training. Under quantity skew, the decomposition distinguishes clients based on their redundancy component, reflecting the larger shared predictive signal of clients with more data. Under feature-and-label noise, PID separates clients by data quality: the clean client~1 displays substantial useful information, whereas progressively corrupted clients contribute less. The clean client is also identified as the only one with unique information. Under the non-IID setting, client~1 is the only client containing classes~0 and~1, so it has predictive information not shared with the other clients. Accordingly, FedPID attributes all its contribution to the unique component, and Figure~\ref{fig:CIFAR-10_iid_non-iid_over_rounds} shows that this component persists across all rounds rather than disappearing later in training. Thus, FedPID correctly identifies client~1 as a specialist.

To localise the unique contribution from client~1, Figure~\ref{fig:non-IID_heatmap} reports class-wise normalised PID components for the non-IID setting at the first round: each cell is the fraction of class-conditioned joint mutual information assigned to a PID component for one client and class. The unique information of client~1 concentrates on classes~0 and~1, exactly where its local data are exclusive; for the remaining classes, contribution is mainly redundant or synergistic across clients~2--5. The redundant and synergistic terms for clients~2--5 vary in this first-round diagnostic due to finite validation data and a single round of training; Appendix~\ref{app:non-iid-last-round-heatmap} shows a more stable last-round profile.

When deciding which clients should participate in a training round, it matters whether a specialist provides information that the other participants lack. In Table~\ref{tab:larger-pools}(b), a specialist's information about classes~0 and~1 is predominantly unique when no other specialist participates and predominantly redundant when another does. Even when considering several scalar baselines together, their combinations in Table~\ref{tab:CIFAR-10_client_comparison} do not provide this decomposition.

\begin{table*}[t]
\centering
\scriptsize
\setlength{\tabcolsep}{2pt}
\caption{Client contribution scores across settings on CIFAR-10. Expected contribution patterns are near-uniform in IID, decreasing for quantity skew and feature-and-label noise; in the non-IID setting, C1 is the specialist client. Error bars for FedPID are reported in Table~\ref{tab:CIFAR10_FedPID_std}.}
\label{tab:CIFAR-10_client_comparison}
\begin{adjustbox}{max width=\textwidth}
\begin{tabular}{lcccccccccccccccccccc}
\toprule
\multicolumn{1}{c}{} & \multicolumn{5}{c}{IID} & \multicolumn{5}{c}{Quantity Skew} & \multicolumn{5}{c}{Feature + Label Noise} & \multicolumn{5}{c}{Non-IID} \\
\cmidrule(lr){2-6}\cmidrule(lr){7-11}\cmidrule(lr){12-16}\cmidrule(lr){17-21}
Method & C1 & C2 & C3 & C4 & C5 & C1 & C2 & C3 & C4 & C5 & C1 & C2 & C3 & C4 & C5 & C1 & C2 & C3 & C4 & C5 \\
\midrule
SV & 0.163 & 0.167 & 0.164 & 0.168 & 0.166 & 0.184 & 0.180 & 0.169 & 0.159 & 0.143 & 0.351 & 0.162 & 0.022 & -0.067 & -0.168 & -0.005 & 0.153 & 0.149 & 0.146 & 0.145 \\
LOO & 0.004 & 0.004 & 0.003 & 0.011 & 0.004 & 0.015 & 0.014 & 0.008 & 0.008 & 0.005 & 0.187 & 0.058 & 0.006 & -0.049 & -0.168 & -0.031 & -0.004 & -0.005 & -0.012 & -0.005 \\
GTG & 0.127 & 0.158 & 0.129 & 0.188 & 0.174 & 0.173 & 0.190 & 0.187 & 0.139 & 0.099 & 0.437 & 0.266 & 0.103 & -0.149 & -0.575 & -0.676 & 0.248 & 0.235 & 0.223 & 0.233 \\
GCS & 0.199 & 0.200 & 0.200 & 0.199 & 0.201 & 0.327 & 0.258 & 0.195 & 0.135 & 0.085 & 0.172 & 0.206 & 0.211 & 0.213 & 0.199 & 0.119 & 0.219 & 0.221 & 0.225 & 0.216 \\
FedPID$_F$ & 0.197 & 0.203 & 0.200 & 0.195 & 0.205 & 0.236 & 0.216 & 0.198 & 0.184 & 0.166 & 0.736 & 0.141 & 0.079 & 0.033 & 0.011 & 0.233 & 0.225 & 0.178 & 0.163 & 0.200 \\
FedPID$_L$ & 0.199 & 0.201 & 0.201 & 0.200 & 0.200 & 0.202 & 0.202 & 0.200 & 0.199 & 0.197 & 0.652 & 0.191 & 0.101 & 0.037 & 0.019 & 0.159 & 0.211 & 0.210 & 0.210 & 0.209 \\
\bottomrule
\end{tabular}
\end{adjustbox}
\end{table*}

\begin{table*}[t]
\centering
\scriptsize
\setlength{\tabcolsep}{2pt}
\caption{Client contribution scores across settings on Fed-ISIC. Error bars are reported in Table~\ref{tab:FedISIC_FedPID_std}.}
\label{tab:FedISIC_client_comparison}
\begin{adjustbox}{max width=\textwidth}
\begin{tabular}{lcccccccccccccccccc}
\toprule
\multicolumn{1}{c}{} & \multicolumn{6}{c}{Clean} & \multicolumn{6}{c}{Feature Noise} & \multicolumn{6}{c}{Label Noise} \\
\cmidrule(lr){2-7}\cmidrule(lr){8-13}\cmidrule(lr){14-19}
Method & C1 & C2 & C3 & C4 & C5 & C6 & C1 & C2 & C3 & C4 & C5 & C6 & C1 & C2 & C3 & C4 & C5 & C6 \\
\midrule
SV & 0.353 & 0.058 & 0.062 & 0.076 & 0.008 & 0.012 & -0.127 & 0.063 & 0.058 & 0.096 & 0.024 & 0.014 & 0.084 & 0.055 & 0.093 & 0.101 & 0.027 & 0.006 \\
LOO & 0.263 & 0.069 & -0.012 & 0.037 & -0.007 & -0.022 & -0.187 & 0.0423 & -0.092 & 0.082 & 0.077 & 0.013 & 0.071 & 0.001 & 0.046 & 0.081 & 0.055 & -0.034 \\
GTG & 0.426 & -0.020 & 0.016 & 0.039 & -0.028 & 0.012 & -0.104 & 0.060 & 0.110 & 0.073 & 0.002 & 0.004 & 0.014 & 0.052 & 0.148 & 0.105 & -0.032 & 0.018 \\
GCS & 0.644 & 0.093 & 0.146 & 0.087 & 0.016 & 0.014 & 0.678 & 0.084 & 0.134 & 0.078 & 0.014 & 0.010 & 0.688 & 0.089 & 0.119 & 0.073 & 0.014 & 0.015 \\
FedPID$_F$ & 0.258 & 0.140 & 0.218 & 0.184 & 0.108 & 0.093 & 0.046 & 0.154 & 0.288 & 0.234 & 0.122 & 0.156 & 0.183 & 0.096 & 0.259 & 0.221 & 0.116 & 0.124 \\
FedPID$_L$ & 0.257 & 0.123 & 0.172 & 0.175 & 0.122 & 0.151 & 0.069 & 0.149 & 0.247 & 0.266 & 0.134 & 0.136 & 0.150 & 0.156 & 0.235 & 0.204 & 0.110 & 0.145 \\
\bottomrule
\end{tabular}
\end{adjustbox}
\end{table*}

\noindent\textbf{Contribution-Score Results.}
Tables~\ref{tab:CIFAR-10_client_comparison} and~\ref{tab:FedISIC_client_comparison} report client contribution scores, with FedPID profiles collapsed using the fixed weights described in Section~\ref{subsec:experimental-setup}. Because the methods use different scales, we compare client orderings within each method. In the IID setting on CIFAR-10, exact Shapley (SV), GCS, and FedPID are close to uniform, while LOO remains small for all clients and GTG-Shapley shows mild variation. Under quantity skew, SV, GCS, and FedPID scores measured at the first round recover the data-size ordering. Under feature-and-label noise, FedPID assigns the largest contribution to the clean client and sharply downweights progressively corrupted clients; in contrast, GCS remains nearly uniform and even ranks corrupted clients above the clean client. The most notable comparison is for the non-IID setting. Client~1 uniquely holds classes~0 and~1 and is therefore the most informationally distinctive participant in the federation, yet exact Shapley assigns it near-zero value, LOO and GTG-Shapley assign it negative scores, and GCS ranks it lowest. The cause is structural: scalar contribution methods score clients by marginal performance impact or alignment with the global update, both of which can obscure specialist predictive information. Instead FedPID scores measured at the first round attribute the value of client~1 to its unique-information component and thus correctly reveal its contribution. In Section~\ref{subsec:specialist-recognition}, we compare the global model's test accuracy on classes~0 and~1 under different aggregation rules. Further contribution experiments with five-client Dirichlet partitions ($\alpha=0.5$) are reported in Appendix~\ref{app:dirichlet-client-results}.

FedPID also detects clients whose apparent participation does not reflect their predictive information: free-rider clients receive practically null scores ($\sim$0.000) and data-inflation clients receive scores roughly 5x lower than genuine clients, because PID measures predictive information about the target (Appendix~\ref{app:additional-cifar-results}). We further test whether clients can artificially increase their contribution scores through confidence manipulation or random model updates. Sharpening the logits by factors of 2 and 5 without changing the predicted classes decreases the mean contribution of both the noisiest client under feature-and-label noise and the specialist client under non-IID settings, with a larger reduction for $\times5$ sharpening. Under IID setting, replacing C5's update with a norm-matched Gaussian random update reduces its mean contribution score from $0.203$ to $0.004$ (Appendix~\ref{app:client-modifications}).

On Fed-ISIC (Table~\ref{tab:FedISIC_client_comparison}), FedPID assigns to C1 the largest score in the clean setting, consistent with it being the largest and most class-diverse centre. When C1 is corrupted, FedPID reduces its score and shifts contribution toward other clean centres, whereas GCS continues to rank C1 highest under both corruptions. Appendix~\ref{app:scalability-robustness} reports 10-client CIFAR-10 runtime and contribution results: FedPID is faster than exact Shapley (6,299s vs 1,708,123s) and GTG-Shapley (11,369s), while retaining decomposition information. Experiments with $K=20$ and $50$ further support FedPID's use beyond fully participating cross-silo FL (Appendix~\ref{app:larger-pools}). We further examine the effect of the number of participating
clients and validation samples on peer-tuple sparsity and PID computation time (Appendix~\ref{app:larger-pools}), as well as the sensitivity of raw PID component estimates to validation-set size in Appendix~\ref{app:validation-stress}.

\begin{table}[t]
\centering
\scriptsize
\setlength{\tabcolsep}{4pt}
\caption{Test accuracy (\%) of PID-based aggregation and baseline aggregation rules on CIFAR-10 with a 30\% class-balanced server validation set. Values are reported as mean ± standard deviation over three seeds.}
\label{tab:pid_aggregation_accuracy}
\begin{adjustbox}{max width=\columnwidth}
\begin{tabular}{lcccc}
\toprule
Method & \shortstack{IID} & \shortstack{Quantity Skew} & \shortstack{Non-IID} & \shortstack{Feature + Label\\Noise} \\
\midrule
FedAvg & $92.29 \pm 0.12$ & $92.46 \pm 0.41$ & $69.26 \pm 0.55$ & $53.40 \pm 1.88$ \\
FedProx & $90.90 \pm 0.10$ & $90.62 \pm 0.16$ & $69.27 \pm 0.45$ & $62.65 \pm 0.40$ \\
Trimmed Mean & $91.98 \pm 0.24$ & $92.07 \pm 0.26$ & $70.98 \pm 0.17$ & $54.36 \pm 0.64$ \\
Coordinate-wise Median & $92.38 \pm 0.34$ & $92.40 \pm 0.14$ & $70.89 \pm 0.20$ & $57.15 \pm 1.41$ \\
Validation-accuracy Weighting & $92.26 \pm 0.18$ & $92.68 \pm 0.08$ & $71.17 \pm 0.04$ & $75.01 \pm 0.53$ \\
Validation-loss Weighting & $\mathbf{92.45 \pm 0.19}$ & $92.58 \pm 0.30$ & $70.88 \pm 0.34$ & $76.47 \pm 0.95$ \\
Krum & $90.10 \pm 0.18$ & $83.91 \pm 0.78$ & $68.89 \pm 0.88$ & $46.80 \pm 1.51$ \\
FedPID$_F$ & $92.15 \pm 0.22$ & $\mathbf{92.83 \pm 0.39}$ & $71.04 \pm 0.14$ & $\mathbf{84.75 \pm 0.52}$ \\
FedPID$_R$ & $92.30 \pm 0.27$ & $92.72 \pm 0.15$ & $\mathbf{71.46 \pm 0.11}$ & $81.99 \pm 0.36$ \\
\bottomrule
\end{tabular}
\end{adjustbox}
\end{table}
\subsection{PID-based Aggregation}
We evaluate whether PID profiles can serve as a control signal for aggregation. We select FedPID's aggregation coefficients using validation performance, without consulting final-test accuracy. We compare against standard baselines and two validation-based weighting methods, which use the same $\mathcal{D}_{\mathrm{val}}$ as FedPID. These validation-based methods assess each client model in isolation, whereas FedPID measures how the client's predictive state relates to the target jointly with the rest of the federation. For aggregation, FedPID$_F$ is the cheaper default when client quality is stable or corrupted from the start, while FedPID$_R$ is preferable when the weighting signal is expected to evolve across rounds.

Table~\ref{tab:pid_aggregation_accuracy} shows similar test accuracies across most methods under IID. Under quantity skew, validation-accuracy weighting, FedPID\(_F\), and FedPID\(_R\) improve slightly over FedAvg, with FedPID\(_F\) achieving the best mean accuracy. Under non-IID, FedPID\(_R\) obtains the highest mean accuracy, followed by validation-accuracy weighting. The largest separation occurs under feature-and-label noise. Validation-loss weighting reaches 76.47\%, compared with 75.01\% for validation-accuracy weighting. FedPID\(_F\) reaches 84.75\%, exceeding the strongest validation-based baseline by 8.3 percentage points and FedAvg (53.40\%) by 31 points. This gap suggests that PID captures useful predictive information beyond standalone validation quality. The advantage of FedPID\(_F\) is consistent with first-round scores preserving a sharper estimate of intrinsic client quality before noisy clients benefit from the federation. Appendix~\ref{app:validation-aggregation} reports further comparisons with smaller and class-imbalanced validation sets.

\subsection{Specialist Information and Class Recognition}
\label{subsec:specialist-recognition}

Figure~\ref{fig:non-IID_heatmap} shows that C1 provides unique information about classes~0 and~1. We investigate whether this information can be exploited during aggregation to improve the global model's accuracy on these two classes. In the CIFAR-10 non-IID experiment in Table~\ref{tab:specialist-recognition}, we compare FedAvg with all five clients, FedAvg without C1, Shapley-values weights derived from Table~\ref{tab:CIFAR-10_client_comparison}, and a FedPID$_R$ using $U+0.05R+0.05S$ to give greater weight to C1.

\begin{table}[!htbp]
\centering
\small
\caption{Test accuracy (\%) in the CIFAR-10 non-IID experiment. Only C1 holds training samples from classes~0 and~1. We report the mean $\pm$ sample standard deviation over three seeds.}
\label{tab:specialist-recognition}
\begin{tabular*}{\linewidth}{@{\extracolsep{\fill}}lccc@{}}
\toprule
Aggregation rule & Overall & Class 0 (airplane) & Class 1 (automobile) \\
\midrule
FedAvg (all clients) & $69.83 \pm 0.45$ & $0.00 \pm 0.00$ & $0.00 \pm 0.00$ \\
FedAvg without C1 & $71.60 \pm 0.42$ & $0.00 \pm 0.00$ & $0.00 \pm 0.00$ \\
SV & $71.58 \pm 0.60$ & $0.00 \pm 0.00$ & $0.00 \pm 0.00$ \\
FedPID$_R$ & $\mathbf{76.86 \pm 1.02}$ & $\mathbf{62.71 \pm 7.76}$ & $\mathbf{53.90 \pm 12.90}$ \\
\bottomrule
\end{tabular*}
\end{table}

Although removing C1 improves FedAvg's overall accuracy, yet both FedAvg models misclassify every test sample from classes~0 and~1 (Table~\ref{tab:specialist-recognition}). The SV aggregation rule assigns zero aggregation weight to C1 and also fails to recognise either class. FedPID$_R$ achieves the highest overall accuracy among the four aggregation rules and is the only method that is able to classify classes 0 and 1. These results illustrate how C1's unique predictive information can benefit the global model under a different aggregation rule.

\section{Limitations}
FedPID evaluates each client relative to its participating peers collectively, without resolving interactions among arbitrary client subsets. It requires labelled server-side validation data, although contribution evaluation remains robust to smaller sets, class imbalance and random label corruption in the tested validation set settings (Appendix~\ref{app:validation-stress}). Discretisation trades confidence detail for denser empirical counts, but peer-tuple sparsity remains a finite-sample limitation as the active set grows (Table~\ref{tab:peer-state-scaling}). Informational contribution does not imply a corresponding gain from aggregation, whose scalarisation coefficients are setting-dependent. PID scoring adds validation and estimation cost; FedPID$_F$ reduces this by using first-round scores. Experiments with larger client pools support use beyond fully participating cross-silo FL, but scalability to much larger client pools remains untested.

\section{Conclusion}
We introduced FedPID, a PID-based framework that decomposes client contribution into unique, redundant, and synergistic predictive information relative to the federation. Its class-conditioned soft-probability tuples make these diagnostics practical within training. Across heterogeneous settings, FedPID reveals informative client ordering from the first round, localises specialist value through class-wise unique information, and exposes contribution structure that can also be converted into a scalar score for contribution-guided weighting of client updates, providing finer-grained diagnostics than scalar utilities and interpretable scores for contribution-guided aggregation. Richer multi-source and continuous PID estimators remain natural future directions.

\subsection*{AI use statement}
The research ideas, method design, equations and experimental results are the authors' own original work. We used generative AI to assist with grammar correction and language polishing and formatting. The authors are responsible for the final content.

\subsection*{Ethics statement}
This work studies client contribution evaluation using CIFAR-10, Fed-ISIC and ImageNet-100. FedPID scores measure predictive information relative to the chosen validation data and participating clients. Applications that use these scores to allocate rewards or select clients should consider whether the validation data represent the populations affected by those decisions.

\subsection*{Reproducibility statement}
Section~\ref{subsec:experimental-setup} describes the experimental protocol and datasets. Appendix~\ref{app:exp-setup} specifies the client partitions and corruption procedures, while Appendix~\ref{app:implementation-details} gives the data splits, model architectures, training schedules, baseline settings and PID implementation details. Appendix~\ref{app:pid-hyperparameter-tuning} reports the bin-count and coefficient studies. The PID definitions and outcome-specific derivation are provided in Appendix~\ref{app:additional_PID_info}.

{\small
\bibliographystyle{iclr2027_conference}
\bibliography{iclr2027_conference}
}

\newpage
\appendix
\section{Additional PID Definition and Diagnostics}\label{app:additional_PID_info}
This appendix provides additional detail on Partial Information Decomposition, including the Williams--Beer PID, illustrative PID examples, an outcome-specific PID decomposition for class-wise diagnostics, the estimator-selection experiment used for FedPID, and the diagnostic result using hard-label PID.

\subsection{Definition of Williams--Beer PID}
\label{ReviewPID}
Here we closely follow the presentation of the PID framework as developed in \citep{williams_nonnegative_2010}. In Appendix~\ref{class_specific_PID} we give the outcome-specific decomposition used for class-wise hard-label diagnostics. Let $S$ be a discrete target and let $R=\{R_1,\ldots,R_n\}$ be a set of source variables. Williams and Beer define redundancy over collections of nonempty source subsets. For a source subset $A \subseteq R$, the mutual information can be written as an expectation of outcome-specific information,
\begin{equation}
    I(S;A)
    =
    \sum_s p(s) I(S=s;A),
\end{equation}
where the specific information that source $A$ provides about the target outcome $S=s$ is
\begin{equation}
    I(S=s;A)
    =
    \sum_a p(a \mid s)
    \left[
        \log_2 \frac{1}{p(s)}
        -
        \log_2 \frac{1}{p(s \mid a)}
    \right]
    =
    \sum_a p(a \mid s)
    \log_2 \frac{p(s \mid a)}{p(s)} .
    \label{eq:specificinfo}
\end{equation}
Thus, $I(S=s;A)$ measures the average reduction in the surprise of outcome $s$ after observing $A$, and $I(S;A)$ averages this quantity over target outcomes.

For a collection of sources $\alpha=\{A_1,\ldots,A_m\}$, the Williams--Beer redundancy measure is the expected minimum specific information given by any source in the collection (the symbols $\alpha$ and $\beta$ in this appendix follow the original Williams--Beer notation for PID lattice nodes and are unrelated to the aggregation coefficients $(\alpha,\beta,\gamma)$ used in Section~\ref{subsec:pid-profile-aggregation}),
\begin{equation}
    I_{\min}(S;\alpha)
    =
    I_{\min}(S;\{A_1,\ldots,A_m\})
    =
    \sum_s p(s) \min_{A_i \in \alpha} I(S=s;A_i).
    \label{eq:imin}
\end{equation}
The minimum is taken separately for each target outcome before averaging because two sources may have the same mutual information about $S$ while carrying information about different outcomes. In that case, $I_{\min}$ counts as redundant only the information that all sources provide about the same target outcomes.

The natural domain of $I_{\min}$ is the set of antichains over nonempty subsets of $R$. Let $\mathcal{P}_1(R)=\mathcal{P}(R)\setminus\{\emptyset\}$, where $\mathcal{P}(R)$ is the power set of $R$. Following Williams and Beer, define
\begin{equation}
    \mathcal{A}(R)
    =
    \left\{
        \alpha \in \mathcal{P}_1(\mathcal{P}_1(R))
        :
        \forall A_i,A_j \in \alpha,\; A_i \not\subset A_j
    \right\}.
\end{equation}
Elements of $\mathcal{A}(R)$ are written using source indices; for example, $\{\{R_1\},\{R_2\}\}$ is denoted $\{1\}\{2\}$ and $\{\{R_1,R_2\}\}$ is denoted $\{12\}$. The redundancy lattice is defined by the partial order
\begin{equation}
    \alpha \preceq \beta
    \quad \Longleftrightarrow \quad
    \forall B \in \beta,\; \exists A \in \alpha \;, A \subseteq B.
    \label{eq:redundancy-lattice-order}
\end{equation}
Intuitively, moving upward in this lattice corresponds to increasingly informative source collections.

\begin{figure}[t]
    \centering
    \includegraphics[width=0.45\textwidth]{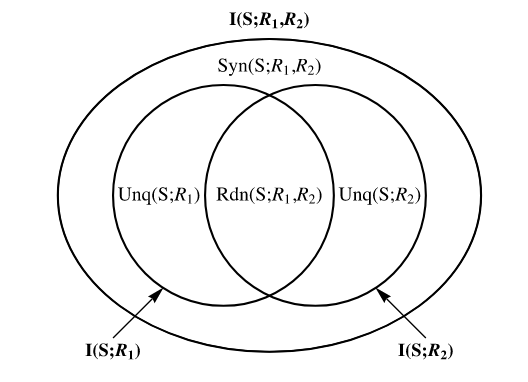}
    \caption{Structure of multivariate information for one target and two sources. Labelled regions correspond to unique information ($\text{Unq}$), redundancy ($\text{Rdn}$), and synergy ($\text{Syn}$) \citep{williams_nonnegative_2010}.}
    \label{fig:PID_illustration}
\end{figure}

The partial information atoms are obtained by Möbius inversion on this lattice. Let $\Pi_R(S;\alpha)$ denote the partial information associated with node $\alpha \in \mathcal{A}(R)$. The cumulative redundancy at a node decomposes as
\begin{equation}
    I_{\min}(S;\alpha)
    =
    \sum_{\beta \preceq \alpha}
    \Pi_R(S;\beta),
    \label{eq:pid-mobius-forward}
\end{equation}
or equivalently,
\begin{equation}
    \Pi_R(S;\alpha)
    =
    I_{\min}(S;\alpha)
    -
    \sum_{\beta \prec \alpha}
    \Pi_R(S;\beta).
    \label{eq:pid-mobius-recursive}
\end{equation}
\citet{williams_nonnegative_2010} proved that the resulting decomposition is such that all terms $ \Pi_R(S;\alpha)$ in the lattice are non-negative (see their Theorem 5). Specifically for the two-source case used in FedPID with sources $R_1$ and $R_2$, as illustrated in Figure~\ref{fig:PID_illustration}, the decomposition contains four atoms:
\begin{align}
    I(S;R_1,R_2)
    &=
    \Pi_R(S;\{1\}\{2\})
    + \Pi_R(S;\{1\})
    + \Pi_R(S;\{2\})
    + \Pi_R(S;\{12\}), \\
    \mathrm{Rdn}(S;R_1,R_2)
    &=
    \Pi_R(S;\{1\}\{2\})
    =
    I_{\min}(S;\{R_1\},\{R_2\}), \\
    \mathrm{Unq}(S;R_1)
    &=
    \Pi_R(S;\{1\})
    =
    I(S;R_1) - \mathrm{Rdn}(S;R_1,R_2), \\
    \mathrm{Unq}(S;R_2)
    &=
    \Pi_R(S;\{2\})
    =
    I(S;R_2) - \mathrm{Rdn}(S;R_1,R_2), \\
    \mathrm{Syn}(S;R_1,R_2)
    &=
    \Pi_R(S;\{12\}) \nonumber\\
    &=
    I(S;R_1,R_2)
    - I(S;R_1)
    - I(S;R_2)
    + \mathrm{Rdn}(S;R_1,R_2).
\end{align}

In the main FedPID construction, this two-source system is instantiated class-wise with $S=Y^{(c)}$, $R_1=Z_k^{(c)}$, and $R_2=Z_{-k}^{(c)}$, where $Y^{(c)}$ is the one-vs-rest binary target, $Z_k^{(c)}$ is the binned class-$c$ predictive state of client $k$, and $Z_{-k}^{(c)}$ is the tuple-valued binned predictive state of the remaining clients. The resulting atoms are the class-conditioned quantities $\mathrm{Unq}_{k,c}^{(t)}$, $\mathrm{Unq}_{-k,c}^{(t)}$, $\mathrm{Rdn}_{k,c}^{(t)}$, and $\mathrm{Syn}_{k,c}^{(t)}$ used in the main text, and their non-negativity follows directly from the standard Williams--Beer result. Appendix~\ref{class_specific_PID} gives the separate outcome-specific decomposition used for the hard-label tuple diagnostic.

\subsection{PID Examples}
\paragraph{Unique information example.}
Let $S \sim \mathrm{Bernoulli}\!\left(\frac{1}{2}\right)$, set $R_1 = S$, and take $R_2$ to be independent of $S$, denoted by $R_2 \perp S$. In this case,
\begin{align*}
    I(S;R_1) &= 1, &
    I(S;R_2) &= 0, &
    I(S;R_1,R_2) &= 1,
\end{align*}
so the entire one bit of information about $S$ is carried uniquely by $R_1$. The PID terms are therefore
\begin{align*}
    \mathrm{Rdn}(S;R_1,R_2) &= 0, &
    \mathrm{Unq}(S;R_1) &= 1, &
    \mathrm{Unq}(S;R_2) &= 0, &
    \mathrm{Syn}(S;R_1,R_2) &= 0.
\end{align*}

\paragraph{Redundant information example.}
Let $S \sim \mathrm{Bernoulli}\!\left(\frac{1}{2}\right)$ and define $R_1 = S$ and $R_2 = S$. Because each predictor is an exact copy of the target,
\begin{align*}
    I(S;R_1) &= 1, &
    I(S;R_2) &= 1, &
    I(S;R_1,R_2) &= 1,
\end{align*}
and the PID decomposition becomes
\begin{align*}
    \mathrm{Rdn}(S;R_1,R_2) &= 1, &
    \mathrm{Unq}(S;R_1) &= 0, &
    \mathrm{Unq}(S;R_2) &= 0, &
    \mathrm{Syn}(S;R_1,R_2) &= 0.
\end{align*}

\paragraph{Synergistic information example.}
Let $R_1 \sim \mathrm{Bernoulli}\!\left(\frac{1}{2}\right)$ and $R_2 \sim \mathrm{Bernoulli}\!\left(\frac{1}{2}\right)$ independently, and define $S = R_1 \oplus R_2$. In this case,
\begin{align*}
    I(S;R_1) &= 0, &
    I(S;R_2) &= 0, &
    I(S;R_1,R_2) &= 1,
\end{align*}
so no information is present in either predictor alone or redundantly, and the entire bit arises from their joint state:
\begin{align*}
    \mathrm{Rdn}(S;R_1,R_2) &= 0, &
    \mathrm{Unq}(S;R_1) &= 0, &
    \mathrm{Unq}(S;R_2) &= 0, &
    \mathrm{Syn}(S;R_1,R_2) &= 1.
\end{align*}

\begin{figure}[t]
    \centering
    \includegraphics[width=0.92\textwidth]{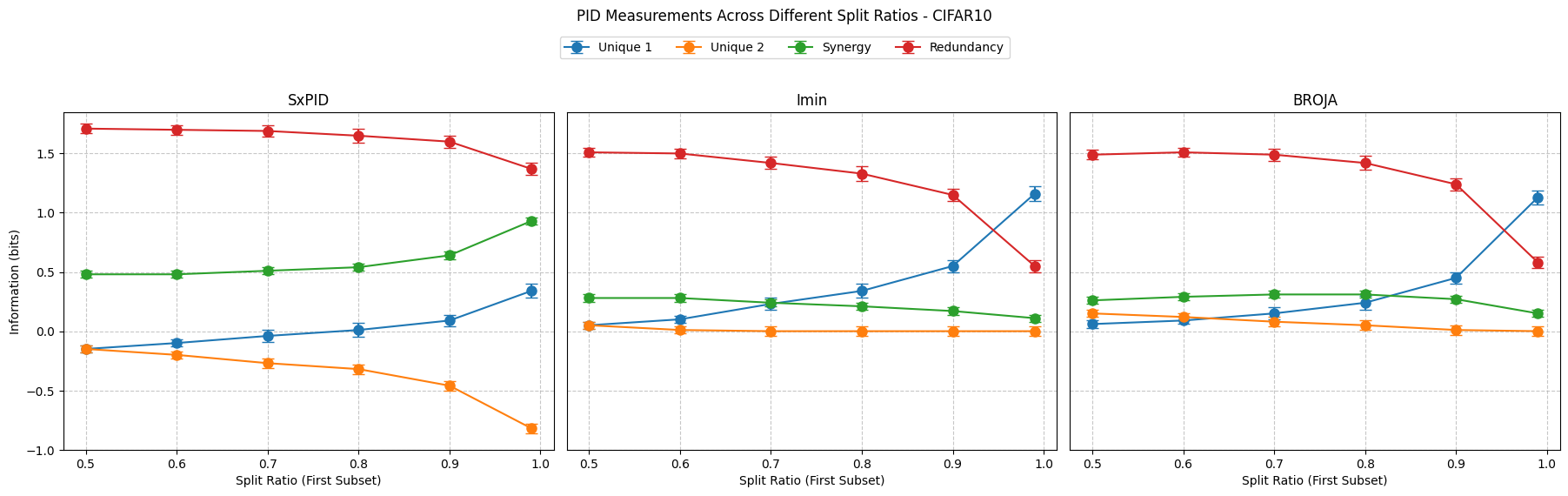}
    \caption{Quantity skew split where client 1 holds 50\%--99\% of the training data and client 2 holds the remainder.}
    \label{fig:select_PID_unbalanced}
\end{figure}

\subsection{Selecting the PID Estimator}
\label{app:pid-estimator-selection}
To choose a PID estimator for the main experiments, we compared SxPID \citep{PhysRevE.103.032149}, $I_{\min}$ \citep{williams_nonnegative_2010}, and BROJA \citep{bertschinger_quantifying_2014} across several controlled settings and report the quantity-skew case here as a representative example. In the quantity skew case (Figure~\ref{fig:select_PID_unbalanced}), both clients contain all classes, so redundancy is expected to dominate. As the data share of client~1 increases, its unique information should increase, while the unique information of client~2 should go to zero. This expected pattern is captured by both $I_{\min}$ and BROJA, whereas SxPID assigns negative unique information to client~2 and exhibits increasing synergy, which is counterintuitive in this setting. Between the two non-negative estimators, $I_{\min}$ separates the two clients earlier: at a split ratio of 0.6, the unique information of client~1 already exceeds that of client~2 under $I_{\min}$, while BROJA still assigns similar values and only differentiates more clearly at larger split ratios. Additionally, BROJA estimation requires solving an optimisation problem over probability distributions \citep{bertschinger_quantifying_2014}, which is substantially more computationally expensive. Finally, as shown in Appendix~\ref{class_specific_PID}, the Williams--Beer approach naturally decomposes the global non-negative PID decomposition into an average of outcome-specific non-negative PID decompositions, while this average interpretation does not hold for the BROJA PID. Overall, we use $I_{\min}$ in the rest of our experiments.

\subsection{An Outcome-specific PID Decomposition for Class-wise Diagnostics}\label{class_specific_PID}
In this paper, class-wise PID diagnostics are obtained in two ways. The main FedPID construction uses one-vs-rest binarisation, so each class $c$ is handled by an ordinary PID with binary target $Y^{(c)}$. Because this binarised target is still a standard discrete PID target, its atoms inherit the usual Williams--Beer $I_{\min}$ non-negativity result and require no separate proof. The hard-label tuple diagnostic in Appendix~\ref{app:hard-label-tuple} instead keeps the multiclass target and uses the outcome-specific decomposition below. In Appendix~\ref{ReviewPID} we have described the PID framework as developed by \citet{williams_nonnegative_2010}. We now show that the PID decomposition operates at the level of each target outcome $S=s$, and that the standard PID decomposition is the resulting average of all outcome-specific PID decompositions. When target outcomes correspond to class labels, this outcome-specific decomposition gives a class-wise view of unique, redundant, and synergistic information.

The standard PID decomposition of \citet{williams_nonnegative_2010} is obtained by Möbius inversion on the lattice, given the relation between the redundancy terms and partial terms as indicated in Eq.~\ref{eq:pid-mobius-forward}. Since the redundancy terms $I_{\min}(S;\alpha)$ are defined as an average over $p(s)$ of the specific information terms $\min_{A_i \in \alpha} I(S=s;A_i)$ (Eq.~\ref{eq:imin}), we examine an extension of the PID framework to specific outcomes, that is, such that
\begin{equation}
    I_{\min}(S;\alpha) =
    \sum_s p(s) I_{\min}(s;\alpha)
    \label{eq:iminspec}
\end{equation}
and
\begin{equation}
    I_{\min}(s;\alpha)=\min_{A_i \in \alpha} I(s;A_i).
    \label{eq:iminspec2}
\end{equation}
We now show that indeed a non-negative Partial Information Decomposition holds for each $S=s$, when defining the cumulative redundancy terms as in Eq.~\ref{eq:iminspec2} and performing Möbius inversion on the lattice to define the outcome-specific partial information terms such that
\begin{equation}
    I_{\min}(s;\alpha)
    =
    \sum_{\beta \preceq \alpha}
    \Pi_R(s;\beta).
    \label{eq:pid-mobius-forwardspec}
\end{equation}

We will now show that the terms $\Pi_R(s;\alpha)$ are non-negative and that $\Pi_R(S;\alpha)$ is the average over $p(s)$ of all terms $\Pi_R(s;\alpha)$, so that the standard PID decomposition is the average of the outcome-specific decompositions.

\begin{theorem}
\label{th1}
The outcome-specific partial terms $\Pi_R(s;\alpha)$ are non-negative.
\end{theorem}

\noindent \textbf{Proof}: The proof follows the same procedure as the original proof in \citep{williams_nonnegative_2010}. For the sake of space, here we highlight the parts of the proof that are left unchanged and focus on the parts of the proof that differ when moving from $\Pi_R(S;\alpha)$ to $\Pi_R(s;\alpha)$. The original proof proceeds sequentially, proving their Theorems 3 and 4 as preliminary steps. We will here explicitly indicate when referring to equations in their paper, and otherwise refer to equations in our work.

First, their Theorem 1 already concerns the specific information $I(S=s;A)$ (Eq.~\ref{eq:specificinfo}), proving its non-negativity. Similarly, their Lemma 1 shows that $I(S=s;A)$ increases monotonically on the lattice. Therefore, because these results are already for $S=s$, we will use them as stated in \citep{williams_nonnegative_2010}. Subsequently, their Theorem 2 states the monotonicity of $I_{\min}(S; \alpha)$ in the lattice. The proof operates by contradiction, arguing that if $\alpha \prec \beta$ and yet $I_{\min}(S; \beta) < I_{\min}(S; \alpha)$, there must be some $S=s'$ such that, for all $A \in \alpha$ and some $B \in \beta$, it happens that $I(S=s'; B) < I(S=s'; A)$. Accordingly, the same proof by contradiction can be adapted to state the monotonicity of any $I_{\min}(S=s; \alpha)$ in the lattice: repeat the same argument but replace $S=s'$ by the specific $S=s$ being considered.

Their Theorem 3 re-expresses $\Pi_R(S;\alpha)$ in the form of their equation A6. It can be checked that the proof of the theorem only relies on structural properties of the lattice and the application of the inclusion-exclusion principle \citep{stanley1999}. The theorem remains valid, replacing their function $f(\mathcal{B})$ by a sum over terms $\Pi_R(s;\beta)$ with $\beta \in \mathcal{B}$, instead of a sum over terms $\Pi_R(S;\beta)$. This is because the theorem only depends on which terms are included in the sum, which is determined by the lattice structure and not by the definition of $f(\mathcal{B})$ with an average over $p(s)$ or for a specific $S=s$. Similarly, their Lemma 2 applies the maximum-minimums identity among sets, which again is a property that is to be applied considering the structure of the lattice and not the definition of the redundancy terms.

Their Theorem 4 re-expresses $\Pi_R(s;\alpha)$ in the form of their equation A7. The proof of Theorem 4 relies on the following properties and previously proven statements: First, it relies on some structural properties. This comprises relying on their Theorem 3 and their Lemma 2, and relying on their equation A4, which again regards some property of the lattice structure. Second, the proof uses their Lemma 1 which, as indicated above, already regards the specific information terms $I(S=s;A)$. Third, the proof uses the definition of the cumulative redundancy terms (Eq.~\ref{eq:imin}) as an average over $p(s)$. It can be checked that all the steps that lead from their expression in their equation A6 to A7 operate internally to the average over $p(s)$ and hence can be applied for a fixed $S=s$.

Based on the preliminaries above, \citep{williams_nonnegative_2010} prove their Theorem 5. As in the case of their Theorem 2, the proof proceeds by contradiction. The sum over $p(s)$ is factored out, and it is argued that in order to obtain a negative $\Pi_R(S;\alpha)$, there must exist at least one $S=s'$ for which a negative term is obtained in the sum. When moving from $\Pi_R(S;\alpha)$ to a specific $\Pi_R(s;\alpha)$, the same argument can be repeated by replacing $S=s'$ with the specific $S=s$ being considered. $\Box$

As a direct consequence of the proof of non-negativity of the outcome-specific partial terms $\Pi_R(s;\alpha)$, it is identified that the standard partial terms of \cite{williams_nonnegative_2010} correspond to the average over $p(s)$ of the outcome-specific terms:

\begin{corollary}
\label{cor1}
The non-negative PID decomposition of the global information about a target $S$ corresponds to the average over $p(s)$ of the outcome-specific non-negative PID decompositions for each outcome $S=s$, such that
\begin{equation}
    \Pi_R(S;\alpha) =
    \sum_s p(s) \Pi_R(s;\alpha).
    \label{eq:piaverage}
\end{equation}
\end{corollary}

\noindent \textbf{Proof}: Because Eq.~\ref{eq:iminspec} writes each cumulative redundancy term as a $p(s)$-weighted average of its outcome-specific counterpart, and M\"obius inversion on a fixed lattice is linear, the same averaging relation holds for the inverted partial terms. From Theorem 5 of \citep{williams_nonnegative_2010}, it is identified that each $\Pi_R(s;\alpha)$ can be expressed as:
\begin{equation}
    \Pi_R(s;\alpha) = \min_{A \in \alpha} I(s;A) - \max_{\beta \in \alpha^{-}} \min_{B \in \beta} I(s; B),
    \label{eq:partialoutcomespecific}
\end{equation}
where $\alpha^{-}$ are the nodes immediately below $\alpha$ in the redundancy lattice.
$\Box$

As a cautionary note, this formulation of the standard non-negative PID as an average of outcome-specific non-negative PID decompositions holds for the measures defined by \cite{williams_nonnegative_2010}, but does not hold in general for any alternative definition of PID terms. In particular, it can be checked that this granularity is lost for a PID defined in \citep{bertschinger_quantifying_2014}. This provides an additional reason to select the Williams--Beer $I_{\min}$ measure when outcome-specific hard-label diagnostics are desired.

\begin{figure}[!htbp]
    \centering
    \includegraphics[width=0.95\textwidth]{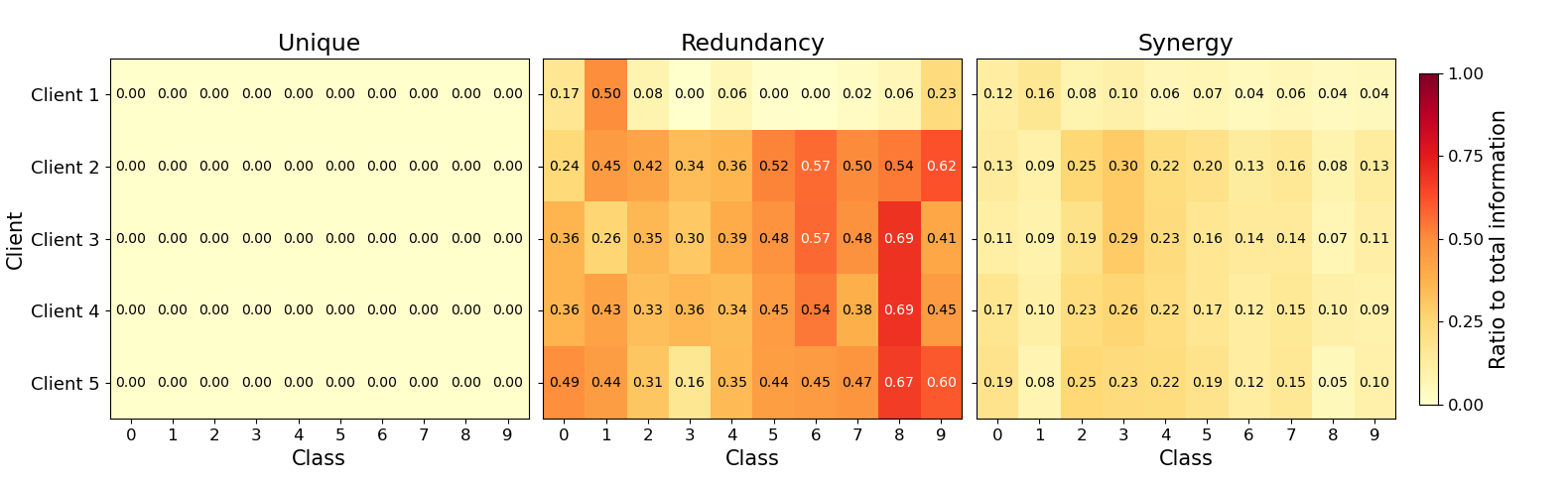}
    \caption{Class-wise normalised PID terms for the CIFAR-10 non-IID split at the first round using hard-label tuple PID.}
    \label{fig:hard-label-tuple-heatmap}
\end{figure}

\subsection{Hard-Label Tuple PID Diagnostic}\label{app:hard-label-tuple}
Figure~\ref{fig:hard-label-tuple-heatmap} repeats the first-round class-wise diagnostic on the CIFAR-10 non-IID split using the hard-label tuple variant, where each source is an argmax prediction and the target remains multiclass; the class-wise normalised PID terms are obtained using the outcome-specific decomposition from Appendix~\ref{class_specific_PID}. Unlike the class-conditioned soft-probability PID in Figure~\ref{fig:non-IID_heatmap}, the hard-label tuple assigns zero unique information to every client, including the specialist client that alone holds classes~0 and~1. It also yields a noisier diagnostic: the hard-label tuple has a larger joint PID space, and the figure assigns visible redundant information to Clients~2--5 for classes~0 and~1 even though those classes are absent from their local data. 

\noindent\textbf{Comparison of soft and hard predictions.}
The comparison between Figures~\ref{fig:non-IID_heatmap} and~\ref{fig:hard-label-tuple-heatmap} changes both the prediction sources and the target formulation. To isolate the effect of the prediction sources, we conduct an additional experiment in the same CIFAR-10 non-IID setting. Within each of three seeds, we keep the binary target $Y^{(c)}=\mathbf{1}[Y=c]$ fixed.

\begin{table}[!htbp]
\centering
\small
\caption{Class-wise PID components (bits) of the specialist client C1 using soft and hard label predictions. Values are reported as mean $\pm$ sample standard deviation
over three seeds.}
\label{tab:matched-soft-hard}
\setlength{\tabcolsep}{5pt}
\begin{tabular}{llccc}
\toprule
Class & Source & Unique ($U$) & Redundant ($R$) & Synergistic ($S$) \\
\midrule
0: airplane
& Soft & $0.050 \pm 0.009$ & $0.000 \pm 0.000$ & $0.000 \pm 0.000$ \\
& Hard & $0.000 \pm 0.000$ & $0.033 \pm 0.008$ & $0.024 \pm 0.007$ \\
\midrule
1: automobile
& Soft & $0.160 \pm 0.022$ & $0.000 \pm 0.000$ & $0.000 \pm 0.000$ \\
& Hard & $0.000 \pm 0.000$ & $0.122 \pm 0.015$ & $0.047 \pm 0.002$ \\
\bottomrule
\end{tabular}
\end{table}

Table~\ref{tab:matched-soft-hard} shows that binned class probabilities reveal positive unique information from C1 about both specialist classes in all three seeds. With hard labels, C1's unique information is zero for both classes. These results support using binned softmax probabilities as sources under finite validation data, as they preserve confidence information that hard argmax predictions discard, allowing the PID profile to localise specialist information.

\section{Additional Experimental Setup Details}
\label{app:exp-setup}
\noindent\textbf{IID setting.}
In the IID setting, training samples are distributed uniformly across clients.

\noindent\textbf{Quantity-skew setting.}
The quantity-skew setting changes client sample size while keeping the same class distribution across clients. For $K$ clients, sample size follows the descending ratio $(K+1):K:\cdots:2$; in the five-client experiments, this gives relative data sizes $6:5:4:3:2$.

\noindent\textbf{Feature-noise setting.}
The feature-noise setting starts from IID and adds noise to the input quality. Client~1 is left uncorrupted, while clients $k=2,\ldots,K$ receive increasing Gaussian noise. With base noise level $\sigma_0$, client $k$ receives noise level $(k-1)\sigma_0$. The noise is added in pixel space and clipped to the valid image range before training, so the corruption affects the features while preserving the class labels.

\noindent\textbf{Label-noise setting.}
The label-noise setting starts from IID and adds noise to the input label. Client~1 is left uncorrupted, while clients $k=2,\ldots,K$ receive increasing label noise. With base label-noise ratio $\rho_0$, client $k$ has corruption ratio $(k-1)\rho_0$. For client $k$, a fraction $\rho_k$ of training labels is replaced by labels sampled uniformly from the incorrect classes, so the images are unchanged but the supervision becomes progressively less reliable.

\noindent\textbf{Feature-and-label-noise setting.}
The feature-and-label-noise setting combines the two progressive corruptions above. Client~1 is left uncorrupted, while clients $k=2,\ldots,K$ receive both feature-noise level $(k-1)\sigma_0$ and label-noise ratio $(k-1)\rho_0$.

\noindent\textbf{Non-IID setting.}
For the non-IID experiment, we use a deterministic five-client split with one exclusive specialist client and four clients that share the remaining class support. Client~1 receives 2{,}500 samples from class~0 and 2{,}500 samples from class~1. Each of Clients~2--5 receives 625 samples from each of classes~2--9. Thus, all clients have 5{,}000 training samples, but Client~1 is the only client with classes~0 and~1, while the other four clients contain the same eight remaining classes.

\noindent\textbf{Dirichlet class-imbalance setting.}
We generate three five-client partitions using three seeds. For each class, we draw allocation proportions over clients from a symmetric Dirichlet distribution with $\alpha=0.5$. A self-balancing allocation excludes clients that have already reached the average client pool size before renormalising the proportions. Every training sample is assigned to one client, and each client pool contains at least ten samples. This produces unequal class proportions with overlapping class support; the remaining training settings follow Appendix~\ref{app:implementation-details}.

\noindent\textbf{Free-rider setting.}
The free-rider setting models clients that participate in the federation but do not perform local learning. Each free-rider returns the current global model unchanged rather than a locally trained update in each global round. We consider $m \in \{1,2,3\}$ free-rider clients.

\noindent\textbf{Data-inflation setting.}
The data-inflation setting models clients that increase their apparent data volume by repeatedly reusing local samples during training. For data inflation, client~5 trains on $n_{\mathrm{distinct}}$ distinct local samples per class, each repeated $\mathrm{factor}$ times; we report results for $n_{\mathrm{distinct}} \in \{1,5,10\}$ and $\mathrm{factor} \in \{500,1000\}$.

\section{Implementation Details}
\label{app:implementation-details}
For CIFAR-10, Fed-ISIC, and ImageNet-100, we use the official train/test splits. Client partitions and corruptions are applied only to the official training split; the official test split is divided into the server validation holdout and the final test set as described in Section~\ref{subsec:experimental-setup}. This gives server-validation/final-test sizes of 3{,}000/7{,}000 for CIFAR-10, 1{,}395/3{,}255 for Fed-ISIC, and 1{,}500/3{,}500 for ImageNet-100. For CIFAR-10 and ImageNet-100, the server validation holdout is class-balanced; for Fed-ISIC, we pool the official test samples across centres and reserve a 30\% class-stratified split, preserving the Fed-ISIC test-set class proportions. Contribution-evaluation baselines use their standard utilities: Shapley-style methods use validation accuracy as the coalition utility, LOO uses the performance change after removing a client, and GCS uses gradient cosine similarity. For aggregation accuracy, FedAvg uses dataset-size-weighted parameter averaging, and FedProx uses the same server averaging with proximal coefficient $\mu=0.01$. Trimmed Mean removes one smallest and one largest client value per coordinate, Coordinate-wise Median takes the coordinate median, and Krum uses Byzantine tolerance $f=1$. FedPID uses aggregation coefficients selected from the grid in Appendix~\ref{app:pid-hyperparameter-tuning}; the default four-bin FedPID estimator uses interior probability edges $(0.1,0.4,0.8)$, giving bins $[0,0.1)$, $[0.1,0.4)$, $[0.4,0.8)$, and $[0.8,1]$. For the same client predictions on a class-balanced validation set, accuracy and balanced accuracy induce identical aggregation weights; we therefore report only validation-accuracy weighting for this criterion.

\noindent\textbf{Corruption levels.}
In Table~\ref{tab:CIFAR-10_client_comparison} and Table~\ref{tab:pid_aggregation_accuracy}, the CIFAR-10 feature-and-label-noise setting uses $\sigma_0=0.1$ and $\rho_0=0.25$. For the 20- and 50-client feature-and-label-noise experiments in Appendix~\ref{app:larger-pools}, we set $\sigma_0=0.4/(K-1)$ and $\rho_0=1/(K-1)$ to preserve the five-client corruption ranges. In Table~\ref{tab:FedISIC_client_comparison}, the Fed-ISIC feature-noise setting uses $\sigma_0=0.25$ and the label-noise setting uses $\rho_0=0.25$. Additional CIFAR-10 appendix diagnostics use $\sigma_0=0.5$ for feature noise and $\rho_0=0.25$ for label noise in the five-client setting, and $\sigma_0=\rho_0=0.1$ in the ten-client setting. ImageNet-100 feature-and-label noise uses $\sigma_0=0.1$ and $\rho_0=0.25$.

\noindent\textbf{FedPID aggregation weights.}
At each PID measurement round, each participating client adds its round-wise score $s_k^{(t)}$ to its accumulator $A_k^{(t)}$; non-participating clients keep their previous accumulator. Aggregation weights are normalised over the current participant set,
\begin{equation}
w_k^{(t)} = \frac{A_k^{(t)}}{\sum_{\ell \in \mathcal{S}^{(t)}} A_\ell^{(t)}},
\qquad k \in \mathcal{S}^{(t)},
\end{equation}
and the server update is
\begin{equation}
\theta^{(t+1)} = \sum_{k \in \mathcal{S}^{(t)}} w_k^{(t)} \theta_k^{(t+1)}.
\end{equation}

On CIFAR-10, we train a ResNet-18 \citep{he2016residual} with 5 clients for 40 global rounds, using 5 local epochs per client in each round. On Fed-ISIC, we use the official Fed-ISIC2019 benchmark with 6 clinical-centre clients and 8 skin-lesion classes, using a pre-trained EfficientNet \citep{pmlr-v97-tan19a} for 5 global rounds with 5 local epochs per client in each round. On ImageNet-100 \mbox{\citep{5206848}}, used for diagnostics only, we train a ResNet-18 with 5 clients for 1 global round and 10 local epochs per client.

\section{Additional Experimental Results}\label{app:additional_exp_results}
This section provides additional FedPID results, including last-round non-IID class-wise diagnostics, further CIFAR-10 settings with 5 clients including Dirichlet class imbalance, extensions to 10-client CIFAR-10 experiments and 20- and 50-client pools under full and partial participation, validation-set stress tests for contribution evaluation and aggregation, diagnostics on ImageNet-100 \citep{5206848}, and hyperparameter tuning over PID measurement frequency, bin count, and PID atom coefficients.

\subsection{Last-Round Non-IID Class-Wise Diagnostic}\label{app:non-iid-last-round-heatmap}
\begin{figure}[!htbp]
    \centering
    \includegraphics[width=0.88\textwidth]{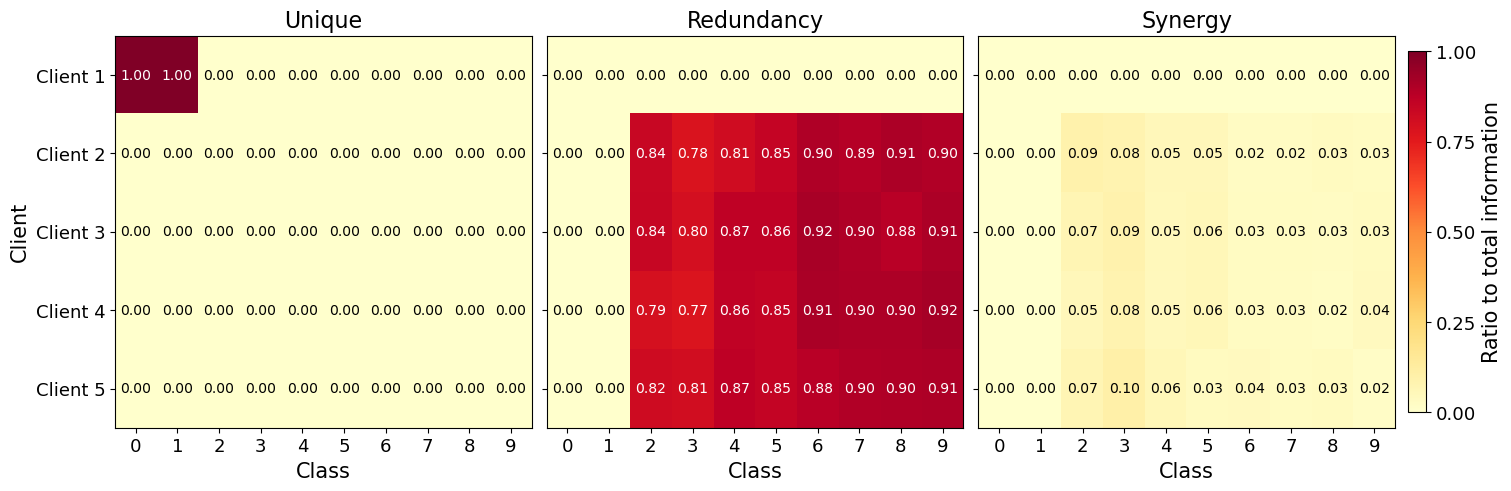}
    \caption{Class-wise normalised PID terms for the CIFAR-10 non-IID split at the last round.}
    \label{fig:non-IID_heatmap_last_round}
\end{figure}

Figure~\ref{fig:non-IID_heatmap_last_round} repeats the CIFAR-10 non-IID diagnostic of class-wise normalised PID terms using the last-round FedPID profile. Client~1 still concentrates its unique information on classes~0 and~1, matching its exclusive class support. For clients~2--5 on classes~2--9, the redundant and synergistic terms are more stable than in the first-round heatmap in Figure~\ref{fig:non-IID_heatmap}. This is consistent with two sources of first-round variability: the tuple-valued source has a high-dimensional empirical state space under finite validation data, and the client models have completed only one global round of training, so their class-wise probability profiles are still less stable. The last-round profile is therefore a diagnostic check on the heatmap structure, while the first-round profile remains the contribution signal used by FedPID$_F$.

\FloatBarrier

\begin{table}[!htbp]
\centering
\scriptsize
\setlength{\tabcolsep}{4pt}
\caption{Client contribution scores of FedPID across CIFAR-10 settings evaluated at the first round. For the feature-noise setting, $\sigma_0=0.5$; for the label-noise setting, $\rho_0=0.25$. Expected contribution patterns are decreasing for feature noise and label noise, with very low contribution assigned to free-riders and data inflators.}
\label{tab:CIFAR-10_additional_client_comparison}
\begin{adjustbox}{max width=\columnwidth}
\begin{tabular}{lccccc}
\toprule
Setting & C1 & C2 & C3 & C4 & C5 \\
\midrule
Feature Noise & $0.680 \pm 0.027$ & $0.108 \pm 0.024$ & $0.086 \pm 0.007$ & $0.065 \pm 0.012$ & $0.061 \pm 0.011$ \\
Label Noise & $0.512 \pm 0.010$ & $0.238 \pm 0.003$ & $0.154 \pm 0.014$ & $0.063 \pm 0.012$ & $0.032 \pm 0.007$ \\
Free-riders: 1 & 0.245 & 0.267 & 0.240 & 0.245 & 0.001 \\
Free-riders: 2 & 0.315 & 0.364 & 0.321 & 0.000 & 0.000 \\
Free-riders: 3 & 0.538 & 0.462 & 0.000 & 0.000 & 0.000 \\
Data-inflation: $n_{\mathrm{distinct}}=1$, factor $=500$ & 0.216 & 0.276 & 0.211 & 0.269 & 0.028 \\
Data-inflation: $n_{\mathrm{distinct}}=1$, factor $=1000$ & 0.211 & 0.267 & 0.239 & 0.247 & 0.036 \\
Data-inflation: $n_{\mathrm{distinct}}=5$, factor $=500$ & 0.258 & 0.226 & 0.221 & 0.245 & 0.050 \\
Data-inflation: $n_{\mathrm{distinct}}=5$, factor $=1000$ & 0.230 & 0.243 & 0.252 & 0.233 & 0.042 \\
Data-inflation: $n_{\mathrm{distinct}}=10$, factor $=500$ & 0.214 & 0.239 & 0.243 & 0.249 & 0.056 \\
Data-inflation: $n_{\mathrm{distinct}}=10$, factor $=1000$ & 0.220 & 0.229 & 0.241 & 0.256 & 0.054 \\
\bottomrule
\end{tabular}
\end{adjustbox}
\end{table}

\subsection{Client Contribution Results on Additional CIFAR-10 Settings}\label{app:additional-cifar-results}
Table~\ref{tab:CIFAR-10_additional_client_comparison} reports FedPID scores measured at the first round on additional CIFAR-10 settings. For feature noise and label noise, the scores are averaged over three independent runs and reported as mean $\pm$ standard deviation. In both settings, FedPID assigns the largest contribution to the uncorrupted client and progressively smaller scores to clients with stronger corruption, showing that PID scores measured at the first round are sensitive to client data quality before aggregation has smoothed the models. The free-rider and data-inflation rows are included as targeted diagnostics of whether FedPID can detect clients whose apparent participation does not correspond to useful predictive information. We therefore report the observed diagnostic score for each configuration without standard deviation. In the free-rider rows, ``Free-riders: $m$'' means that $m$ clients are free-riders in the federation. Free-rider clients return the unchanged global model, so their binned predictive distributions match the previous round's global state, and FedPID assigns near-zero contribution to the free-rider clients: C5 when there is one free-rider, C4--C5 when there are two, and C3--C5 when there are three. In the data-inflation rows, the inflated client reuses a small number of distinct local samples with different duplication factors. Across all inflation settings, FedPID assigns the inflated client, C5, a substantially smaller score than the other clients, indicating that the PID score reflects predictive information rather than apparent local dataset size.
\FloatBarrier

\clearpage
\subsubsection{Dirichlet Class-Imbalanced Client Data}\label{app:dirichlet-client-results}
\begin{figure}[!htbp]
\centering
\includegraphics[width=\textwidth]{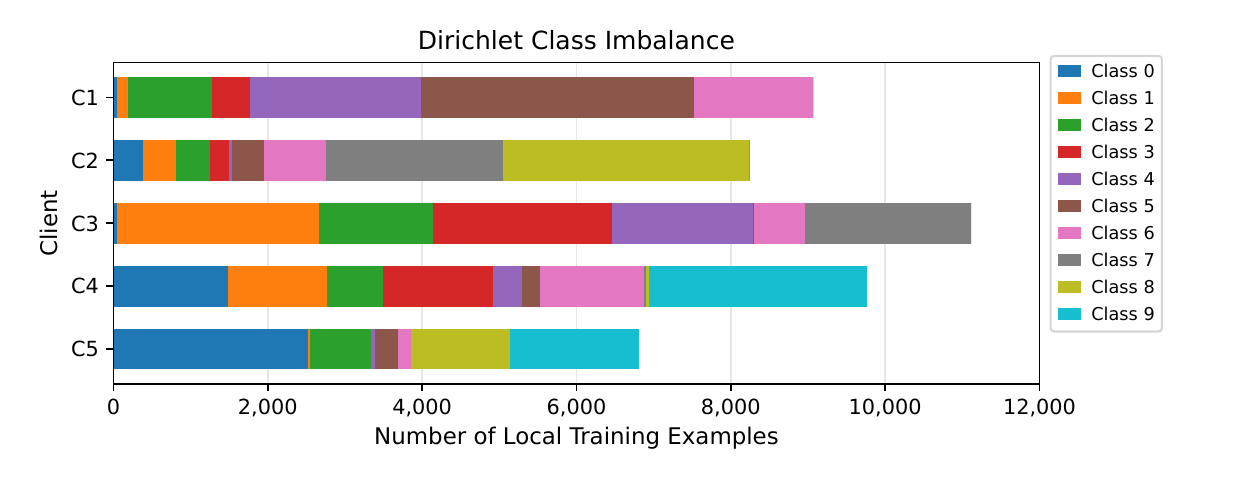}
\caption{Class distribution of each client's local training data for the Dirichlet partition in Table~\ref{tab:dirichlet-client-contribution} ($\alpha=0.5$). Colours indicate classes~0--9; counts exclude each client's local hold-out set. C1 has no samples from classes~7--9.}
\label{fig:dirichlet-client-distribution}
\end{figure}

We evaluate three five-client partitions with class-imbalanced data generated from a Dirichlet distribution ($\alpha=0.5$), allowing class support to overlap across clients. Partition details are given in Appendix~\ref{app:exp-setup}. Table~\ref{tab:dirichlet-client-contribution} and Figure~\ref{fig:dirichlet-client-distribution} show one of these partitions.

\begin{table}[!htbp]
\centering
\small
\caption{Client contribution scores for the five-client Dirichlet partition ($\alpha=0.5$) on CIFAR-10 shown in Figure~\ref{fig:dirichlet-client-distribution}. All methods use the same partition.}
\label{tab:dirichlet-client-contribution}
\begin{adjustbox}{max width=\textwidth}
\begin{tabular}{lccccc}
\toprule
\multicolumn{6}{c}{Dirichlet class imbalance ($\alpha=0.5$)} \\
Method & C1 & C2 & C3 & C4 & C5 \\
\midrule
SV & $0.116$ & $0.183$ & $0.128$ & $0.211$ & $0.160$ \\
LOO & $0.002$ & $0.021$ & $0.004$ & $0.050$ & $0.026$ \\
GTG & $-0.181$ & $0.303$ & $-0.097$ & $0.349$ & $0.106$ \\
GCS & $0.192$ & $0.172$ & $0.273$ & $0.231$ & $0.132$ \\
FedPID$_F$ & $0.186$ & $0.196$ & $0.188$ & $0.253$ & $0.176$ \\
FedPID$_L$ & $0.159$ & $0.226$ & $0.169$ & $0.247$ & $0.199$ \\
\bottomrule
\end{tabular}
\end{adjustbox}
\end{table}

Under Dirichlet class imbalance (Table~\ref{tab:dirichlet-client-contribution}), FedPID$_F$ scores range from 0.176 to 0.253, while FedPID$_L$ scores range from 0.159 to 0.247. The class-conditioned PID profiles retain their interpretation under overlapping class support. In this partition, C1 has no samples from classes~7--9 (Figure~\ref{fig:dirichlet-client-distribution}), and its first-round PID attributes all measured information about these classes to its peers. The other two partitions show the same first-round pattern for classes absent from a client's local data, supporting FedPID's ability to reveal class-specific information supplied by peers. These results complement the controlled specialist split and extend the evidence for class-wise contribution evaluation to overlapping client class distributions.
\FloatBarrier

\subsubsection{Logit Sharpening and Random Model Updates} \label{app:client-modifications}
Clients cannot directly submit fabricated confidence values in FedPID. The server computes probabilities from uploaded models on the global validation set and evaluates PID before aggregation.

We test both confidence manipulation and a random model update. At the first measurement, we sharpen the manipulated client's logits by factors of 2 and 5 in the feature-and-label-noise setting (for C5) and non-IID setting (for the specialist C1), without changing its class predictions. We also test a five-client IID federation in which C5 uploads a Gaussian random parameter update matched to the norm of its ordinary update. C1--C4's uploads and the validation samples are identical between the normal and manipulated runs, and all PID profiles are recomputed.

\begin{table}[!htbp]
\centering
\small
\setlength{\tabcolsep}{4pt}
\caption{Normalised contribution scores for the manipulated
client on CIFAR-10 at the first PID measurement. Values are
reported as mean $\pm$ sample standard deviation over three seeds.}
\label{tab:client-modifications}
\begin{tabular*}{\linewidth}{@{\extracolsep{\fill}}llcc@{}}
\toprule
Setting and client & Modification & Normal run & Manipulated run \\
\midrule
Feature + Label Noise, C5 & Sharpen $\times2$
& $0.020\pm0.005$ & $0.019\pm0.005$ \\
Feature + Label Noise, C5 & Sharpen $\times5$
& $0.020\pm0.005$ & $0.018\pm0.005$ \\
\addlinespace[2pt]
Non-IID, C1 & Sharpen $\times2$
& $0.230\pm0.010$ & $0.207\pm0.009$ \\
Non-IID, C1 & Sharpen $\times5$
& $0.230\pm0.010$ & $0.191\pm0.012$ \\
\addlinespace[2pt]
IID, C5 & Random update
& $0.203\pm0.008$ & $0.004\pm0.004$ \\
\bottomrule
\end{tabular*}
\end{table}

In the confidence manipulation runs, the mean contribution of the manipulated clients decreases, and $\times5$ sharpening produces a larger reduction than $\times2$ sharpening in both settings (Table~\ref{tab:client-modifications}). Under the random update, C5 receives almost zero contribution in every seed.

\noindent\textbf{Byzantine client settings.}
The feature-and-label-noise and label-noise experiments provide additional evidence: C5 has 100\% of its labels changed to incorrect classes in both settings. In the label-noise setting (Table~\ref{tab:CIFAR-10_additional_client_comparison}), C5 receives a score of $0.032\pm0.007$, compared with $0.512\pm0.010$ for C1 (clean labels).

\FloatBarrier

\subsection{Scalability and Robustness}\label{app:scalability-robustness}
We report the run-to-run stability of the FedPID scores from Tables~\ref{tab:CIFAR-10_client_comparison} and~\ref{tab:FedISIC_client_comparison} in Tables~\ref{tab:CIFAR10_FedPID_std} and~\ref{tab:FedISIC_FedPID_std}.

\begin{table*}[!htbp]
\centering
\scriptsize
\setlength{\tabcolsep}{2pt}
\caption{Standard deviations of FedPID client contribution scores across CIFAR-10 settings, corresponding to Table~\ref{tab:CIFAR-10_client_comparison}.}
\label{tab:CIFAR10_FedPID_std}
\begin{adjustbox}{max width=\textwidth}
\begin{tabular}{lcccccccccccccccccccc}
\toprule
\multicolumn{1}{c}{} & \multicolumn{5}{c}{IID} & \multicolumn{5}{c}{Quantity Skew} & \multicolumn{5}{c}{Feature + Label Noise} & \multicolumn{5}{c}{Non-IID} \\
\cmidrule(lr){2-6}\cmidrule(lr){7-11}\cmidrule(lr){12-16}\cmidrule(lr){17-21}
Method & C1 & C2 & C3 & C4 & C5 & C1 & C2 & C3 & C4 & C5 & C1 & C2 & C3 & C4 & C5 & C1 & C2 & C3 & C4 & C5 \\
\midrule
FedPID$_F$ & 0.006 & 0.007 & 0.006 & 0.002 & 0.005 & 0.005 & 0.010 & 0.007 & 0.011 & 0.008 & 0.012 & 0.007 & 0.002 & 0.000 & 0.003 & 0.007 & 0.009 & 0.007 & 0.013 & 0.014 \\
FedPID$_L$ & 0.000 & 0.000 & 0.001 & 0.000 & 0.001 & 0.001 & 0.001 & 0.001 & 0.001 & 0.000 & 0.012 & 0.006 & 0.003 & 0.004 & 0.002 & 0.003 & 0.001 & 0.001 & 0.002 & 0.001 \\
\bottomrule
\end{tabular}
\end{adjustbox}
\end{table*}

\begin{table*}[!htbp]
\centering
\scriptsize
\setlength{\tabcolsep}{2pt}
\caption{Standard deviations of FedPID client contribution scores across Fed-ISIC settings, corresponding to Table~\ref{tab:FedISIC_client_comparison}.}
\label{tab:FedISIC_FedPID_std}
\begin{adjustbox}{max width=\textwidth}
\begin{tabular}{lcccccccccccccccccc}
\toprule
\multicolumn{1}{c}{} & \multicolumn{6}{c}{Clean} & \multicolumn{6}{c}{Feature Noise} & \multicolumn{6}{c}{Label Noise} \\
\cmidrule(lr){2-7}\cmidrule(lr){8-13}\cmidrule(lr){14-19}
Method & C1 & C2 & C3 & C4 & C5 & C6 & C1 & C2 & C3 & C4 & C5 & C6 & C1 & C2 & C3 & C4 & C5 & C6 \\
\midrule
FedPID$_F$ & 0.023 & 0.021 & 0.011 & 0.027 & 0.029 & 0.019 & 0.005 & 0.046 & 0.103 & 0.132 & 0.016 & 0.009 & 0.040 & 0.025 & 0.034 & 0.031 & 0.023 & 0.017 \\
FedPID$_L$ & 0.014 & 0.017 & 0.013 & 0.011 & 0.011 & 0.018 & 0.022 & 0.046 & 0.007 & 0.025 & 0.018 & 0.016 & 0.004 & 0.010 & 0.028 & 0.015 & 0.005 & 0.003 \\
\bottomrule
\end{tabular}
\end{adjustbox}
\end{table*}
\FloatBarrier

We also examine exact Shapley values for the CIFAR-10 IID setting after only one global round of training. Table~\ref{tab:SV_iid_per_run_client_contributions} reports per-run client contributions across three independent runs; because the clients have equal data distributions, the expected contribution should be close to uniform. However, after only one round, exact Shapley is unstable and assigns negative scores to some clients.

\begin{table}[!htbp]
\centering
\scriptsize
\setlength{\tabcolsep}{6pt}
\caption{Client contribution scores for each independent run after one training round using exact Shapley value (SV).}
\label{tab:SV_iid_per_run_client_contributions}
\begin{tabular}{lccccc}
\toprule
Run & C1 & C2 & C3 & C4 & C5 \\
\midrule
Run 1 & 0.006 & 0.016 & -0.004 & 0.005 & 0.003 \\
Run 2 & 0.004 & 0.024 & -0.002 & 0.000 & -0.001 \\
Run 3 & 0.014 & 0.032 & 0.002 & -0.020 & -0.006 \\
\bottomrule
\end{tabular}
\end{table}
\FloatBarrier

\filbreak
We further evaluate FedPID with 10 clients under IID, quantity-skew, feature-noise, and label-noise settings. Table~\ref{tab:CIFAR10_10client_fedpid} shows that FedPID preserves the expected contribution structure as the federation size increases. Under IID, scores measured at the first and last rounds remain close to uniform. Under quantity skew, scores measured at the first round broadly track client data size, assigning larger contributions to larger clients up to small adjacent variations, whereas scores measured at the last round become nearly uniform after training, indicating that the trained models eventually provide similar predictive information despite different local sample counts. Under label noise, FedPID assigns progressively smaller contributions to increasingly corrupted clients. Under feature noise, FedPID$_L$ shows a clean quality ordering, while FedPID$_F$ still assigns the largest scores to the clean and least corrupted clients but is less strictly ordered among intermediate clients. These results indicate that FedPID remains stable and interpretable beyond the five-client setting used in the main diagnostic experiments.

\noindent\textbf{Runtime comparison.}
Under FedPID's class-conditioned soft-probability tuple construction, one PID measurement round requires one validation pass for each participating client and approximately $|\mathcal{S}^{(t)}|C$ two-source PID solves, one for each evaluated client and class. Table~\ref{tab:runtime_comparison} reports the computational cost of contribution-evaluation methods on CIFAR-10 with 5 and 10 clients. Final runtime denotes the time required to obtain one final contribution vector for all clients after an FL run, while per-round runtime denotes the average time required to produce one round-wise contribution during training. FedPID runtimes are reported under the FedPID$_R$ schedule (per-round measurement); FedPID$_F$ requires only the round-1 cost. All experiments were run using an NVIDIA A100 GPU. At 5 clients, FedPID is comparable to GTG-Shapley (2{,}739\,s final and 68\,s per round vs.\ 2{,}451\,s and 61\,s); at 10 clients, FedPID is faster (6{,}299\,s and 157\,s vs.\ 11{,}369\,s and 284\,s) while retaining PID decomposition information.

\begin{table*}[!htbp]
\centering
\scriptsize
\setlength{\tabcolsep}{3pt}
\caption{FedPID client scores on CIFAR-10 with 10 clients. For feature noise, $\sigma_0=0.1$, and for label noise, $\rho_0=0.1$.}
\label{tab:CIFAR10_10client_fedpid}
\begin{adjustbox}{max width=\textwidth}
\begin{tabular}{lcccccccc}
\toprule
\multicolumn{1}{c}{} & \multicolumn{2}{c}{IID} & \multicolumn{2}{c}{Quantity Skew} & \multicolumn{2}{c}{Feature Noise} & \multicolumn{2}{c}{Label Noise} \\
\cmidrule(lr){2-3}\cmidrule(lr){4-5}\cmidrule(lr){6-7}\cmidrule(lr){8-9}
Client & FedPID$_F$ & FedPID$_L$ & FedPID$_F$ & FedPID$_L$ & FedPID$_F$ & FedPID$_L$ & FedPID$_F$ & FedPID$_L$ \\
\midrule
C1  & $0.097 \pm 0.005$ & $0.100 \pm 0.000$ & $0.129 \pm 0.004$ & $0.101 \pm 0.001$ & $0.192 \pm 0.012$ & $0.299 \pm 0.004$ & $0.199 \pm 0.001$ & $0.160 \pm 0.002$ \\
C2  & $0.106 \pm 0.009$ & $0.100 \pm 0.000$ & $0.117 \pm 0.008$ & $0.101 \pm 0.001$ & $0.141 \pm 0.018$ & $0.209 \pm 0.008$ & $0.174 \pm 0.006$ & $0.155 \pm 0.001$ \\
C3  & $0.095 \pm 0.006$ & $0.101 \pm 0.000$ & $0.109 \pm 0.004$ & $0.101 \pm 0.001$ & $0.089 \pm 0.012$ & $0.124 \pm 0.003$ & $0.146 \pm 0.010$ & $0.146 \pm 0.001$ \\
C4  & $0.106 \pm 0.002$ & $0.100 \pm 0.000$ & $0.110 \pm 0.002$ & $0.101 \pm 0.000$ & $0.075 \pm 0.012$ & $0.086 \pm 0.002$ & $0.123 \pm 0.002$ & $0.134 \pm 0.002$ \\
C5  & $0.105 \pm 0.008$ & $0.100 \pm 0.000$ & $0.100 \pm 0.014$ & $0.100 \pm 0.001$ & $0.084 \pm 0.009$ & $0.067 \pm 0.006$ & $0.098 \pm 0.002$ & $0.121 \pm 0.001$ \\
C6  & $0.096 \pm 0.006$ & $0.100 \pm 0.000$ & $0.103 \pm 0.004$ & $0.100 \pm 0.000$ & $0.075 \pm 0.017$ & $0.054 \pm 0.003$ & $0.092 \pm 0.005$ & $0.104 \pm 0.002$ \\
C7  & $0.102 \pm 0.012$ & $0.100 \pm 0.000$ & $0.096 \pm 0.002$ & $0.099 \pm 0.000$ & $0.097 \pm 0.009$ & $0.044 \pm 0.001$ & $0.068 \pm 0.001$ & $0.083 \pm 0.001$ \\
C8  & $0.092 \pm 0.015$ & $0.100 \pm 0.000$ & $0.084 \pm 0.013$ & $0.099 \pm 0.000$ & $0.089 \pm 0.006$ & $0.045 \pm 0.005$ & $0.050 \pm 0.003$ & $0.057 \pm 0.003$ \\
C9  & $0.103 \pm 0.006$ & $0.100 \pm 0.000$ & $0.080 \pm 0.002$ & $0.099 \pm 0.000$ & $0.076 \pm 0.004$ & $0.037 \pm 0.002$ & $0.029 \pm 0.003$ & $0.030 \pm 0.003$ \\
C10 & $0.098 \pm 0.007$ & $0.100 \pm 0.000$ & $0.071 \pm 0.004$ & $0.099 \pm 0.000$ & $0.082 \pm 0.007$ & $0.034 \pm 0.001$ & $0.020 \pm 0.004$ & $0.009 \pm 0.001$ \\
\bottomrule
\end{tabular}
\end{adjustbox}
\end{table*}

\begin{table*}[!htbp]
\centering
\scriptsize
\setlength{\tabcolsep}{4pt}
\caption{Computational cost comparison on CIFAR-10 in seconds. Final runtime denotes the time required to obtain one final contribution vector for all clients after an FL run. Per-round runtime denotes the average time required to produce one round-wise contribution during training.}
\label{tab:runtime_comparison}
\begin{tabular}{lccccc}
\toprule
& & \multicolumn{2}{c}{5 Clients} & \multicolumn{2}{c}{10 Clients} \\
\cmidrule(lr){3-4}\cmidrule(lr){5-6}
Method & Round-wise Scores & Final Runtime (s) & Per-Round Runtime (s) & Final Runtime (s) & Per-Round Runtime (s) \\
\midrule
Exact Shapley (SV) & No & 29{,}475 & -- & 1{,}708{,}123 & -- \\
GTG-Shapley & Yes & 2{,}451 & 61 & 11{,}369 & 284 \\
FedPID & Yes & 2{,}739 & 68 & 6{,}299 & 157 \\
\bottomrule
\end{tabular}
\end{table*}

\filbreak
\subsubsection{Larger Client Pools with Full and Partial Participation}\label{app:larger-pools}
We further evaluate FedPID with $K=20$ and $K=50$ clients under full and partial participation. For IID, quantity skew and feature-and-label noise, partial participation samples $m=10$ clients uniformly without replacement in each round. We use CIFAR-10 over three seeds, following the training, validation, and PID settings in Section~\ref{subsec:experimental-setup} and Appendix~\ref{app:implementation-details}. PID is measured every round during training. Quantity skew is evaluated under full and partial participation, with target client sample counts in the ratio $(K+1):K:\cdots:2$, following Appendix~\ref{app:exp-setup}.

To account for unequal participation counts, we normalise client scores within each round and then average over the rounds in which each client participates. Let $T_k$ denote those rounds and $m=|\mathcal S^{(t)}|$, which is fixed within each experiment. With the scalar score $s_k^{(t)}$ from Section~\ref{subsec:pid-profile-aggregation}, define
\begin{equation}
q_k^{(t)}=\frac{s_k^{(t)}}{\sum_{\ell\in\mathcal S^{(t)}}s_\ell^{(t)}},
\qquad
\bar q_k=\frac{1}{|T_k|}\sum_{t\in T_k}q_k^{(t)}.
\end{equation}

We use $\bar{q}_k$ only to compare clients. The average excludes rounds before client $k$ joins and any later rounds it skips. Aggregation weights depend on the accumulated scores $A_k^{(t)}$ (Appendix~\ref{app:implementation-details}). With 20 or 50 clients per pool, reporting every client’s score would make the table difficult to read. We therefore summarise contribution patterns using mean absolute deviation from uniform scores under IID and Spearman correlations with client sample count and corruption order under quantity skew and noise, respectively.

Under IID, we report the mean absolute deviation $\mathrm{MAD}=K^{-1}\sum_{k=1}^{K}|\bar q_k-1/m|$, where zero denotes equal contribution. Under quantity skew, we report the Spearman correlation between $\bar q_k$ and client sample count. Under feature-and-label noise, we report the Spearman correlation between $\bar q_k$ and increasing corruption order, where $-1$ denotes perfectly decreasing contribution. We use this same normalisation and averaging order for full and partial participation; the participation means are not renormalised across the full client pool. Thus, the uniform reference is $1/10$ under partial participation and $1/K$ under full participation.

We also evaluate multiple specialist clients under partial participation, using four specialists in the $K=20$ pool and ten in the $K=50$ pool, with five active clients per round. Specialists hold only classes 0--1; the remaining clients hold only classes 2--9. The training set is partitioned into equally sized, non-overlapping client datasets. For each focal specialist, we group its participating rounds according to whether the peer tuple contains another specialist. We average the PID components over classes 0--1 and all focal-specialist appearances within each group, then report the mean and standard deviation across three seeds.

\begin{table}[!htbp]
\centering
\small
\setlength{\tabcolsep}{4pt}
\caption{Client contribution evaluation in larger CIFAR-10 pools. (a) Scalar-score diagnostics under full participation or ten active clients per round. (b) Specialist-class PID components in bits with five active clients per round. Values are mean $\pm$ standard deviation over three seeds.}
\label{tab:larger-pools}
\textbf{(a) IID, quantity skew and feature-and-label noise}\par\smallskip
\begin{adjustbox}{max width=\textwidth}
\begin{tabular}{llcccc}
\toprule
Pool $K$ & Participation & Active $m$ & IID MAD & \shortstack{Quantity skew\\Spearman $\rho$} & \shortstack{Noise\\Spearman $\rho$} \\
\midrule
20 & Partial & 10 & $0.00074 \pm 0.00013$ & $0.874 \pm 0.020$ & $-0.995 \pm 0.002$ \\
20 & Full & 20 & $0.00039 \pm 0.00003$ & $0.866 \pm 0.020$ & $-0.994 \pm 0.003$ \\
50 & Partial & 10 & $0.00212 \pm 0.00036$ & $0.777 \pm 0.033$ & $-0.986 \pm 0.005$ \\
50 & Full & 50 & $0.00031 \pm 0.00002$ & $0.922 \pm 0.009$ & $-0.993 \pm 0.002$ \\
\bottomrule
\end{tabular}
\end{adjustbox}
\par\medskip
\textbf{(b) Multiple specialists under partial participation}\par\smallskip
\begin{adjustbox}{max width=\textwidth}
\begin{tabular}{cccccc}
\toprule
Pool $K$ & Specialists & \shortstack{Another specialist\\in peer tuple} & Unique & Redundant & Synergistic \\
\midrule
20 & 4 & Absent & $0.1285 \pm 0.0105$ & $0.0000 \pm 0.0000$ & $0.0000 \pm 0.0000$ \\
20 & 4 & Present & $0.0080 \pm 0.0022$ & $0.1059 \pm 0.0037$ & $0.0098 \pm 0.0015$ \\
50 & 10 & Absent & $0.0892 \pm 0.0068$ & $0.0000 \pm 0.0000$ & $0.0000 \pm 0.0000$ \\
50 & 10 & Present & $0.0064 \pm 0.0017$ & $0.0707 \pm 0.0191$ & $0.0082 \pm 0.0006$ \\
\bottomrule
\end{tabular}
\end{adjustbox}
\end{table}

Table~\ref{tab:larger-pools}(a) shows that IID contribution scores remain close to uniform under both full and partial participation. Under quantity skew, scores are positively associated with client sample count under both participation settings: mean Spearman correlations are $0.866$ and $0.922$ under full participation, and $0.874$ and $0.777$ under partial participation, for $K=20$ and $50$, respectively. Under feature-and-label noise, FedPID assigns progressively smaller contributions to increasingly corrupted clients. Table~\ref{tab:larger-pools}(b) shows that the focal specialist's information about classes 0--1 is predominantly unique when no other specialist participates, but predominantly redundant when the peer tuple contains another specialist. This pattern holds in the mean for all three seeds at both pool sizes, showing how the profile changes with the participating peers. These results support FedPID's use beyond fully participating cross-silo FL in the tested client pools.

\noindent\textbf{Peer-tuple sparsity and PID computation time.}
We vary the number of participating clients and validation samples to examine the tuple estimator. Here $K$ is the total client pool, $m$ is the number of clients participating in a training round, and $N_{\mathrm{val}}$ is the number of validation samples. Using CIFAR-10 IID predictions from the $K=50$ pool in Table~\ref{tab:larger-pools}(a), we select subsets of clients' saved predictions, varying $m\in\{5,10,20,50\}$ and $N_{\mathrm{val}}\in\{250,500,1000,3000\}$ at rounds 1 and 40 across three training seeds.

For each evaluated client and target class, a \emph{joint peer state} is the vector of its peers' binned predictions for that class. We count the observed joint peer states across the $N_{\mathrm{val}}$ validation images and the percentage of images whose state occurs only once (singleton images). These quantities are averaged over clients, classes and three seeds. The CPU time column averages rounds 1 and 40 and three seeds. It measures PID calculation from saved predictions and excludes model inference.

\begin{table}[!htbp]
\centering
\footnotesize
\setlength{\tabcolsep}{4pt}
\caption{Peer-tuple sparsity and PID computation time on IID
CIFAR-10 with $m$ participating clients and $N_{\mathrm{val}}$
validation images. We report the smallest and largest
validation-set sizes evaluated.}
\label{tab:peer-state-scaling}
\begin{tabular*}{\linewidth}{@{\extracolsep{\fill}}crccccc@{}}
\toprule
$m$ & $N_{\mathrm{val}}$
& \multicolumn{2}{c}{Observed joint peer states}
& \multicolumn{2}{c}{Singleton images (\%)}
& Mean PID \\
\cmidrule(lr){3-4}\cmidrule(lr){5-6}
 & & Round 1 & Round 40 & Round 1 & Round 40 & time (s) \\
\midrule
5  & 250   & 27.1   & 28.3  & 3.77  & 6.91  & 0.012 \\
5  & 3,000 & 50.1   & 83.7  & 0.29  & 0.91  & 0.126 \\
\addlinespace[2pt]
10 & 250   & 101.4  & 49.6  & 29.55 & 17.25 & 0.029 \\
10 & 3,000 & 510.6  & 399.8 & 9.76  & 10.51 & 0.351 \\
\addlinespace[2pt]
20 & 250   & 166.5  & 62.4  & 61.11 & 23.26 & 0.077 \\
20 & 3,000 & 1533.5 & 617.5 & 44.86 & 19.27 & 1.023 \\
\addlinespace[2pt]
50 & 250   & 204.7  & 73.6  & 78.94 & 28.22 & 0.308 \\
50 & 3,000 & 2209.3 & 776.2 & 70.74 & 24.86 & 4.271 \\
\bottomrule
\end{tabular*}
\end{table}

Larger validation sets reduce the percentage of singleton images. For every tested $m$, the percentage of singleton images decreases as $N_{\mathrm{val}}$ increases, both after 1 and 40 rounds. For example, with $m=50$, increasing $N_{\mathrm{val}}$ from 250 to 3000 reduces it from $78.94\%$ to $70.74\%$ in round 1 and from $28.22\%$ to $24.86\%$ in round 40. These results quantify the finite-sample behaviour acknowledged in Section~6. Raw components also change with validation size. At $m=5$ in round 1, mean synergy changes from $0.04602$ to $0.01890$ bits as $N_{\mathrm{val}}$ increases from 250 to 3000. For complementary results showing how the raw information components change with validation-set size, see Table~\ref{tab:raw-pid-validation-size}.

The number of participating clients determines the per-round computational cost. Even when $K\gg50$, only the $m$ participating clients enter the round's PID calculation, so each client's peer tuple has $m-1$ coordinates. Increasing the total pool $K$ while holding $m$ fixed therefore does not increase the tuple dimension or the per-round computational complexity. Each PID measurement requires $m$ validation passes and $mC$ two-source PID calculations, where $C$ is the number of classes, with $O(Cm^2N_{\mathrm{val}}\log N_{\mathrm{val}})$ work for grouping the observed predictions by row sorting. At $N_{\mathrm{val}}=3000$, mean CPU PID time increases from $0.126$ seconds at $m=5$ to $4.271$ seconds at $m=50$.

\filbreak
\subsubsection{Validation-set Stress Tests}\label{app:validation-stress}
We further evaluate FedPID under IID, quantity skew, non-IID and feature-and-label noise using five validation-set settings. The smaller sets contain 500 or 1{,}000 class-balanced samples (5\% or 10\% of the official CIFAR-10 test split). The class-imbalanced set contains 1{,}000 samples (10\%), with unequal class counts sampled using a symmetric Dirichlet distribution with $\alpha=1$. For label corruption, we use the original class-balanced set of 3{,}000 samples (30\%) and replace 300 or 600 randomly selected labels (10\% or 20\%) with labels sampled uniformly from the incorrect classes. The remaining settings follow Appendix~\ref{app:implementation-details}.

\begin{table}[!htbp]
\centering
\scriptsize
\setlength{\tabcolsep}{2pt}
\caption{FedPID$_L$ client contribution scores under different validation-set settings on CIFAR-10. Size percentages refer to the official test split; class distributions are shown before label corruption.}
\label{tab:validation-stress}
\begin{adjustbox}{max width=\textwidth}
\begin{tabular}{lccccccc}
\toprule
\shortstack{Validation\\size} & \shortstack{Class\\distribution} & \shortstack{Label\\corruption} & C1 & C2 & C3 & C4 & C5 \\
\midrule
\multicolumn{8}{l}{\textbf{IID}} \\
\midrule
500 (5\%) & Balanced & 0\% & $0.199 \pm 0.001$ & $0.200 \pm 0.001$ & $0.201 \pm 0.001$ & $0.202 \pm 0.002$ & $0.199 \pm 0.002$ \\
1{,}000 (10\%) & Balanced & 0\% & $0.200 \pm 0.001$ & $0.200 \pm 0.002$ & $0.200 \pm 0.001$ & $0.200 \pm 0.002$ & $0.199 \pm 0.002$ \\
1{,}000 (10\%) & Dirichlet ($\alpha=1$) & 0\% & $0.199 \pm 0.001$ & $0.202 \pm 0.001$ & $0.199 \pm 0.001$ & $0.200 \pm 0.002$ & $0.201 \pm 0.001$ \\
3{,}000 (30\%) & Balanced & 10\% & $0.200 \pm 0.000$ & $0.200 \pm 0.000$ & $0.200 \pm 0.001$ & $0.201 \pm 0.001$ & $0.200 \pm 0.001$ \\
3{,}000 (30\%) & Balanced & 20\% & $0.200 \pm 0.001$ & $0.200 \pm 0.001$ & $0.200 \pm 0.002$ & $0.200 \pm 0.001$ & $0.200 \pm 0.001$ \\
\midrule
\multicolumn{8}{l}{\textbf{Quantity skew}} \\
\midrule
500 (5\%) & Balanced & 0\% & $0.201 \pm 0.001$ & $0.202 \pm 0.003$ & $0.200 \pm 0.001$ & $0.200 \pm 0.002$ & $0.199 \pm 0.002$ \\
1{,}000 (10\%) & Balanced & 0\% & $0.202 \pm 0.002$ & $0.202 \pm 0.002$ & $0.199 \pm 0.001$ & $0.198 \pm 0.001$ & $0.199 \pm 0.001$ \\
1{,}000 (10\%) & Dirichlet ($\alpha=1$) & 0\% & $0.202 \pm 0.001$ & $0.202 \pm 0.002$ & $0.199 \pm 0.001$ & $0.198 \pm 0.001$ & $0.199 \pm 0.002$ \\
3{,}000 (30\%) & Balanced & 10\% & $0.201 \pm 0.000$ & $0.201 \pm 0.002$ & $0.200 \pm 0.001$ & $0.200 \pm 0.001$ & $0.198 \pm 0.000$ \\
3{,}000 (30\%) & Balanced & 20\% & $0.201 \pm 0.001$ & $0.202 \pm 0.001$ & $0.200 \pm 0.001$ & $0.199 \pm 0.001$ & $0.198 \pm 0.001$ \\
\midrule
\multicolumn{8}{l}{\textbf{Non-IID}} \\
\midrule
500 (5\%) & Balanced & 0\% & $0.152 \pm 0.005$ & $0.213 \pm 0.002$ & $0.213 \pm 0.001$ & $0.212 \pm 0.001$ & $0.211 \pm 0.003$ \\
1{,}000 (10\%) & Balanced & 0\% & $0.151 \pm 0.009$ & $0.214 \pm 0.001$ & $0.212 \pm 0.003$ & $0.214 \pm 0.002$ & $0.210 \pm 0.004$ \\
1{,}000 (10\%) & Dirichlet ($\alpha=1$) & 0\% & $0.119 \pm 0.183$ & $0.221 \pm 0.045$ & $0.220 \pm 0.045$ & $0.221 \pm 0.046$ & $0.219 \pm 0.048$ \\
3{,}000 (30\%) & Balanced & 10\% & $0.150 \pm 0.007$ & $0.213 \pm 0.002$ & $0.211 \pm 0.000$ & $0.213 \pm 0.003$ & $0.212 \pm 0.003$ \\
3{,}000 (30\%) & Balanced & 20\% & $0.144 \pm 0.015$ & $0.214 \pm 0.004$ & $0.214 \pm 0.002$ & $0.215 \pm 0.004$ & $0.214 \pm 0.005$ \\
\midrule
\multicolumn{8}{l}{\textbf{Feature-and-label noise}} \\
\midrule
500 (5\%) & Balanced & 0\% & $0.588 \pm 0.011$ & $0.224 \pm 0.008$ & $0.114 \pm 0.012$ & $0.050 \pm 0.004$ & $0.024 \pm 0.002$ \\
1{,}000 (10\%) & Balanced & 0\% & $0.624 \pm 0.020$ & $0.207 \pm 0.006$ & $0.106 \pm 0.012$ & $0.043 \pm 0.004$ & $0.020 \pm 0.002$ \\
1{,}000 (10\%) & Dirichlet ($\alpha=1$) & 0\% & $0.667 \pm 0.082$ & $0.183 \pm 0.040$ & $0.096 \pm 0.032$ & $0.037 \pm 0.010$ & $0.017 \pm 0.002$ \\
3{,}000 (30\%) & Balanced & 10\% & $0.624 \pm 0.017$ & $0.200 \pm 0.010$ & $0.108 \pm 0.011$ & $0.046 \pm 0.001$ & $0.022 \pm 0.003$ \\
3{,}000 (30\%) & Balanced & 20\% & $0.600 \pm 0.020$ & $0.211 \pm 0.006$ & $0.113 \pm 0.014$ & $0.052 \pm 0.006$ & $0.026 \pm 0.001$ \\
\bottomrule
\end{tabular}
\end{adjustbox}
\end{table}

Table~\ref{tab:validation-stress} shows that IID contribution scores remain close to uniform across clients under all five validation-set settings. Under quantity skew, final contribution scores also remain close to uniform. Under feature-and-label noise, FedPID assigns progressively smaller contributions to increasingly corrupted clients, preserving the expected ordering.

We also examine FedPID$_F$ under the same five validation set settings. Its scores remain balanced under IID. Under quantity skew, mean first-round scores follow the client data-size ordering. Under feature-and-label noise, scores decrease with increasing client corruption in all three seeds for every validation set setting. Overall, these results support the robustness of FedPID's contribution estimates under IID and feature-and-label noise across the tested validation set settings.

\newpage
\noindent\textbf{Sensitivity of raw PID estimates to validation-set size.}
We further investigate how the raw PID components vary with the number of validation samples. For each setting and seed, we fix the five clients' predictions from the final round of FedAvg, recorded after local training and before aggregation. We estimate PID on subsets of 250, 500, 1{,}000 and 3{,}000 validation samples. Under feature-and-label noise ($\sigma_0=0.1$, $\rho_0=0.25$), C1 is clean and C2 has the lowest non-zero noise level. In Table~\ref{tab:raw-pid-validation-size}, the joint mutual information $I_{\mathrm{joint}}=U+U_{\mathrm{peers}}+R+S$ includes the information unique to the tuple of the other four clients.

\begin{table}[!htb]
\centering
\footnotesize
\setlength{\tabcolsep}{3pt}
\renewcommand{\arraystretch}{0.95}
\caption{Class-prior-weighted PID estimates on CIFAR-10 by
validation-set size $N_{\mathrm{val}}$. Values are the mean
$\pm$ sample standard deviation in bits across three seeds,
rounded to three decimal places.}
\label{tab:raw-pid-validation-size}
\begin{tabular*}{\linewidth}{@{\extracolsep{\fill}}lrcccc@{}}
\toprule
Setting and client & $N_{\mathrm{val}}$ & Unique ($U$)
& Redundant ($R$) & Synergistic ($S$) & $I_{\mathrm{joint}}$ \\
\midrule
IID (C1)
& 250 & $0.000 \pm 0.000$ & $0.405 \pm 0.010$
& $0.002 \pm 0.004$ & $0.434 \pm 0.007$ \\
& 500 & $0.000 \pm 0.000$ & $0.389 \pm 0.009$
& $0.005 \pm 0.001$ & $0.430 \pm 0.007$ \\
& 1{,}000 & $0.000 \pm 0.000$ & $0.385 \pm 0.003$
& $0.006 \pm 0.002$ & $0.425 \pm 0.002$ \\
& 3{,}000 & $0.000 \pm 0.000$ & $0.380 \pm 0.004$
& $0.005 \pm 0.001$ & $0.420 \pm 0.001$ \\
\midrule
Quantity skew (C1)
& 250 & $0.001 \pm 0.001$ & $0.415 \pm 0.009$
& $0.003 \pm 0.005$ & $0.438 \pm 0.004$ \\
& 500 & $0.000 \pm 0.000$ & $0.397 \pm 0.009$
& $0.002 \pm 0.004$ & $0.429 \pm 0.007$ \\
& 1{,}000 & $0.000 \pm 0.000$ & $0.397 \pm 0.006$
& $0.004 \pm 0.001$ & $0.431 \pm 0.004$ \\
& 3{,}000 & $0.000 \pm 0.000$ & $0.386 \pm 0.006$
& $0.006 \pm 0.000$ & $0.421 \pm 0.004$ \\
\midrule
Specialist (C1)
& 250 & $0.027 \pm 0.003$ & $0.000 \pm 0.000$
& $0.000 \pm 0.000$ & $0.339 \pm 0.018$ \\
& 500 & $0.028 \pm 0.002$ & $0.000 \pm 0.000$
& $0.000 \pm 0.000$ & $0.324 \pm 0.004$ \\
& 1{,}000 & $0.026 \pm 0.002$ & $0.000 \pm 0.000$
& $0.000 \pm 0.000$ & $0.319 \pm 0.003$ \\
& 3{,}000 & $0.026 \pm 0.001$ & $0.000 \pm 0.000$
& $0.000 \pm 0.000$ & $0.308 \pm 0.003$ \\
\midrule
Noise (C1, clean)
& 250 & $0.053 \pm 0.013$ & $0.272 \pm 0.020$
& $0.066 \pm 0.006$ & $0.403 \pm 0.022$ \\
& 500 & $0.062 \pm 0.003$ & $0.253 \pm 0.015$
& $0.066 \pm 0.002$ & $0.386 \pm 0.017$ \\
& 1{,}000 & $0.078 \pm 0.012$ & $0.230 \pm 0.003$
& $0.061 \pm 0.001$ & $0.370 \pm 0.010$ \\
& 3{,}000 & $0.104 \pm 0.004$ & $0.200 \pm 0.002$
& $0.045 \pm 0.002$ & $0.349 \pm 0.001$ \\
\midrule
Noise (C2, noisy)
& 250 & $0.000 \pm 0.000$ & $0.177 \pm 0.023$
& $0.023 \pm 0.005$ & $0.403 \pm 0.022$ \\
& 500 & $0.000 \pm 0.000$ & $0.174 \pm 0.014$
& $0.023 \pm 0.003$ & $0.386 \pm 0.017$ \\
& 1{,}000 & $0.000 \pm 0.000$ & $0.168 \pm 0.006$
& $0.024 \pm 0.001$ & $0.370 \pm 0.010$ \\
& 3{,}000 & $0.000 \pm 0.000$ & $0.162 \pm 0.004$
& $0.022 \pm 0.001$ & $0.349 \pm 0.001$ \\
\bottomrule
\end{tabular*}
\end{table}
\FloatBarrier

In the IID, quantity-skew and specialist settings, the raw PID components largely settle as validation-set size increases, with very small changes from 500 samples onwards. In the IID and quantity-skew settings, redundancy remains dominant and changes by less than $3\%$ between 500 and 3{,}000 samples, while unique information remains zero and synergy remains small. The specialist's unique information stays around $0.026$--$0.028$ bits across all four sizes, with zero redundancy and synergy. Total joint MI also changes only slightly between 500 and 3{,}000 samples in these three settings. In the feature-and-label-noise setting, C2's unique information remains zero, synergy stays around $0.022$--$0.024$ bits, and redundancy decreases only slightly. C1's components show some variation across validation sizes, suggesting that more validation samples may be needed for these estimates to settle. Nevertheless, the clean client C1 consistently exhibits higher unique, redundant and synergistic information than noisy clients at every validation size.

\noindent\textbf{Bootstrap resampling supports a stable PID profile in this IID run.}
For the five-client IID models at round 40 (seed 42), we recompute PID on 2{,}000 resamples of the 3{,}000 validation images. Each resample draws 300 images per class with replacement, keeping each selected image's label and all clients' predictions together; the models remain fixed. For C1, redundancy is $0.3832$ bits with an approximate 95\% percentile confidence interval (CI) of $[0.3757, 0.3934]$, synergy is $0.00449$ with a CI of $[0.00237, 0.00617]$, and unique information is $0.000$. These intervals indicate a highly stable estimate of the overall profile under validation resampling in this setting/run.

\filbreak
\subsubsection{Validation-set Sensitivity of Client Aggregation}\label{app:validation-aggregation}
We further evaluate FedPID$_F$ and FedPID$_R$ against validation-accuracy and validation-loss weighting under IID, quantity skew, non-IID and feature-and-label noise. We use the 5\% and 10\% balanced validation sets and the 10\% class-imbalanced validation set defined in Appendix~\ref{app:validation-stress}, reporting balanced-validation-accuracy weighting separately only for the class-imbalanced set. On the balanced sets, the two accuracy criteria are equivalent, so we retain the validation-accuracy results as the single accuracy-weighting baseline. The remaining training settings follow Appendix~\ref{app:implementation-details}.

MI and CMI are included as coefficient settings within FedPID (Appendix~\ref{app:pid-hyperparameter-tuning}). For each FedPID variant and validation-set setting, we select one configuration by the highest mean validation accuracy across three seeds. Within each run, the checkpoint is selected by validation accuracy, and its test accuracy is used for reporting only.

\begin{table}[!htb]
\centering
\footnotesize
\setlength{\tabcolsep}{4pt}
\caption{Client-aggregation test accuracy (\%) on CIFAR-10 with smaller and class-imbalanced validation sets. Values are mean $\pm$ standard deviation over three seeds for the checkpoint with the highest validation accuracy in each run. Validation sizes refer to the official test split. Dashes indicate that balanced-accuracy weighting is represented by the equivalent validation-accuracy criterion on balanced sets.}
\label{tab:validation-aggregation}
\begin{adjustbox}{max width=\textwidth}
\begin{tabular}{lccc}
\toprule
Aggregation method & \shortstack{500 (5\%)\\Balanced} & \shortstack{1{,}000 (10\%)\\Balanced} & \shortstack{1{,}000 (10\%)\\Dirichlet ($\alpha=1$)} \\
\midrule
\multicolumn{4}{l}{\textbf{IID}} \\
\midrule
Validation accuracy & $92.40 \pm 0.43$ & $91.99 \pm 0.36$ & $92.25 \pm 0.32$ \\
Balanced validation accuracy & --- & --- & $92.18 \pm 0.39$ \\
Validation loss & $\mathbf{92.48 \pm 0.34}$ & $92.26 \pm 0.34$ & $92.25 \pm 0.07$ \\
FedPID$_F$ & $92.05 \pm 0.51$ & $92.16 \pm 0.69$ & $92.47 \pm 0.42$ \\
FedPID$_R$ & $92.17 \pm 0.34$ & $\mathbf{92.60 \pm 0.44}$ & $\mathbf{92.49 \pm 0.20}$ \\
\midrule
\multicolumn{4}{l}{\textbf{Quantity skew}} \\
\midrule
Validation accuracy & $92.44 \pm 0.31$ & $92.51 \pm 0.29$ & $92.46 \pm 0.23$ \\
Balanced validation accuracy & --- & --- & $92.71 \pm 0.14$ \\
Validation loss & $92.53 \pm 0.29$ & $92.48 \pm 0.25$ & $92.61 \pm 0.34$ \\
FedPID$_F$ & $\mathbf{92.73 \pm 0.21}$ & $\mathbf{92.81 \pm 0.19}$ & $92.61 \pm 0.18$ \\
FedPID$_R$ & $92.69 \pm 0.16$ & $92.70 \pm 0.23$ & $\mathbf{92.77 \pm 0.43}$ \\
\midrule
\multicolumn{4}{l}{\textbf{Non-IID}} \\
\midrule
Validation accuracy & $71.24 \pm 0.47$ & $71.24 \pm 0.47$ & $71.49 \pm 0.68$ \\
Balanced validation accuracy & --- & --- & $71.12 \pm 0.34$ \\
Validation loss & $70.35 \pm 0.47$ & $70.42 \pm 0.47$ & $70.95 \pm 0.86$ \\
FedPID$_F$ & $71.31 \pm 0.26$ & $71.38 \pm 0.04$ & $\mathbf{73.49 \pm 3.14}$ \\
FedPID$_R$ & $\mathbf{71.45 \pm 0.51}$ & $\mathbf{74.64 \pm 1.29}$ & $72.76 \pm 1.68$ \\
\midrule
\multicolumn{4}{l}{\textbf{Feature-and-label noise}} \\
\midrule
Validation accuracy & $73.30 \pm 1.20$ & $73.92 \pm 1.47$ & $75.65 \pm 0.12$ \\
Balanced validation accuracy & --- & --- & $74.42 \pm 0.93$ \\
Validation loss & $75.34 \pm 1.46$ & $76.03 \pm 0.54$ & $76.77 \pm 0.59$ \\
FedPID$_F$ & $\mathbf{84.88 \pm 0.13}$ & $\mathbf{85.46 \pm 0.54}$ & $\mathbf{85.18 \pm 0.98}$ \\
FedPID$_R$ & $84.64 \pm 0.95$ & $85.01 \pm 1.08$ & $84.87 \pm 0.84$ \\
\bottomrule
\end{tabular}
\end{adjustbox}
\end{table}
\FloatBarrier

Table~\ref{tab:validation-aggregation} shows that FedPID$_F$ and FedPID$_R$ outperform all reported validation-based baselines under feature-and-label noise across the smaller and class-imbalanced validation sets. FedPID$_F$ achieves 84.88--85.46\%, compared with 75.34--76.77\% for validation-loss weighting, the strongest validation-based baseline. Under non-IID data, the best FedPID variant also obtains higher mean accuracy than the validation-based baselines in all three validation set settings. Under IID and quantity skew, accuracies remain closely grouped across methods. These results show that FedPID-guided aggregation retains its advantage for noisy clients with smaller and class-imbalanced validation sets, while remaining competitive in the other settings.

\filbreak
\subsection{Experimental Results on ImageNet-100}\label{app:ImageNet-100_results}
Table~\ref{tab:imagenet100_fedpid} reports FedPID scores measured at the first round under IID, quantity-skew, and feature-and-label-noise settings. The resulting client contributions follow the expected patterns. Under IID, the scores are close to uniform across clients. Under quantity skew, the scores increase with client data volume, assigning the largest contribution to the client with the largest local dataset and the smallest contribution to the client with the smallest local dataset. Under feature-and-label noise, FedPID assigns most of the contribution to the uncorrupted client and gives very small scores to the heavily corrupted clients. This stronger separation on ImageNet-100 suggests that, as the task becomes more complex, FedPID remains sensitive to client quality and does not assign high contribution to clients whose local signal is dominated by corrupted features and labels.

\begin{table*}[!htbp]
\centering
\scriptsize
\setlength{\tabcolsep}{8pt}
\caption{Client contribution scores across ImageNet-100 settings. For the feature-and-label-noise setting, $\sigma_0=0.1$ and $\rho_0=0.25$. Expected contribution patterns are near-uniform in IID, decreasing for quantity skew and feature-and-label noise.}
\label{tab:imagenet100_fedpid}
\begin{tabular}{lccc}
\toprule
Client & IID & Quantity Skew & Feature + Label Noise \\
\midrule
C1 & $0.194 \pm 0.001$ & $0.363 \pm 0.028$ & $0.909 \pm 0.008$ \\
C2 & $0.201 \pm 0.014$ & $0.245 \pm 0.009$ & $0.078 \pm 0.005$ \\
C3 & $0.199 \pm 0.008$ & $0.191 \pm 0.010$ & $0.010 \pm 0.002$ \\
C4 & $0.200 \pm 0.011$ & $0.134 \pm 0.012$ & $0.001 \pm 0.001$ \\
C5 & $0.206 \pm 0.001$ & $0.067 \pm 0.005$ & $0.001 \pm 0.000$ \\
\bottomrule
\end{tabular}
\end{table*}

\subsection{Hyperparameter Tuning}\label{app:pid-hyperparameter-tuning}
\noindent\textbf{PID Measurement Frequency.}
We first evaluate whether FedPID should recompute the PID decomposition throughout training. Table~\ref{tab:pid_measurement_frequency_accuracy} compares FedPID$_F$ with FedPID$_R$ using validation accuracy and the default aggregation coefficients with four bins. Under this fixed-coefficient tuning comparison, FedPID$_F$ matches or slightly outperforms FedPID$_R$ across all four CIFAR-10 settings. The gap is small in IID and quantity skew, indicating that the PID scores measured at the first round are already sufficient when client structure is stable. The difference is larger under feature-and-label noise, where the behaviour is consistent with the client scores in Table~\ref{tab:CIFAR-10_client_comparison}: in the feature-and-label-noise setting, the uncorrupted client receives a larger score measured at the first round than at the last round, while the corrupted clients receive higher scores at the last round. As training proceeds, noisy clients can partially benefit from repeated federation with the global model and the other clients, making their late-round predictions appear more informative despite corrupted local data. Using PID scores measured at the first round therefore preserves a sharper estimate of underlying client quality.

\begin{table*}[!htbp]
\centering
\scriptsize
\setlength{\tabcolsep}{4pt}
\caption{Validation accuracy (\%) under two PID measurement schedules across CIFAR-10 settings.}
\label{tab:pid_measurement_frequency_accuracy}
\begin{tabular}{lcccc}
\toprule
Method & IID & Quantity Skew & Feature + Label Noise & Non-IID \\
\midrule
FedPID$_F$ & $\mathbf{93.33 \pm 0.06}$ & $\mathbf{93.63 \pm 0.09}$ & $\mathbf{84.00 \pm 0.33}$ & $\mathbf{70.43 \pm 0.42}$ \\
FedPID$_R$ & $93.24 \pm 0.22$ & $93.55 \pm 0.11$ & $82.16 \pm 1.02$ & $69.97 \pm 0.45$ \\
\bottomrule
\end{tabular}%
\end{table*}

\noindent\textbf{Bin count.}
We next study the sensitivity of FedPID to the number of discretisation bins used for PID estimation. Table~\ref{tab:bin-count_tuning_CE} reports client contribution scores measured at the first round for two representative heterogeneous settings. Under feature-and-label noise, all bin counts identify the same qualitative structure: the least corrupted client receives the dominant contribution, while the most corrupted clients are assigned near-zero scores. Two bins produce the sharpest separation, whereas four and eight bins distribute slightly more contribution to intermediate-quality clients, but the ordering remains consistent. Under non-IID data, the scores remain broadly distributed across clients for all bin counts, showing that the decomposition does not collapse to a single client as the bin resolution changes. The exact allocation varies with the discretisation level, but the contribution pattern remains stable. Table~\ref{tab:pid_measurement_frequency_bins_accuracy} further evaluates the effect of bin count on downstream validation accuracy in the feature-and-label-noise setting. The two-bin configuration obtains the highest validation accuracy for both FedPID$_F$ and FedPID$_R$, while performance decreases as the number of bins increases. This trend is consistent with the estimation trade-off in discretised information measures: with a fixed validation set, increasing the number of bins increases the number of empirical joint states that must be estimated, making the PID estimate sparser and potentially noisier. Although a larger validation set could reduce this sparsity, this will not always be feasible. We therefore keep the validation/test split fixed and use the bin-count tuning to assess which discretisation is most stable under the same evaluation budget. FedPID$_F$ remains stronger than FedPID$_R$ for every bin count, reinforcing the observation that a stable estimate from the PID scores measured at the first round is effective in noisy-client settings.

\begin{table*}[!htbp]
\centering
\scriptsize
\setlength{\tabcolsep}{6pt}
\caption{Client contribution scores at the first round across CIFAR-10 settings under different PID bin counts. For the feature-and-label-noise setting, $\sigma_0=0.1$ and $\rho_0=0.25$.}
\label{tab:bin-count_tuning_CE}
\begin{tabular}{lcccccc}
\toprule
\multicolumn{1}{c}{Client} & \multicolumn{3}{c}{Feature + Label Noise} & \multicolumn{3}{c}{Non-IID} \\
\cmidrule(lr){2-4}\cmidrule(lr){5-7}
& 2 bins & 4 bins & 8 bins & 2 bins & 4 bins & 8 bins \\
\midrule
C1 & $0.875 \pm 0.012$ & $0.736 \pm 0.012$ & $0.673 \pm 0.036$ & $0.211 \pm 0.020$ & $0.233 \pm 0.007$ & $0.194 \pm 0.009$ \\
C2 & $0.108 \pm 0.010$ & $0.141 \pm 0.007$ & $0.170 \pm 0.025$ & $0.206 \pm 0.020$ & $0.225 \pm 0.009$ & $0.220 \pm 0.013$ \\
C3 & $0.015 \pm 0.002$ & $0.079 \pm 0.002$ & $0.100 \pm 0.003$ & $0.190 \pm 0.015$ & $0.178 \pm 0.007$ & $0.202 \pm 0.007$ \\
C4 & $0.001 \pm 0.000$ & $0.033 \pm 0.000$ & $0.035 \pm 0.006$ & $0.156 \pm 0.012$ & $0.163 \pm 0.013$ & $0.171 \pm 0.009$ \\
C5 & $0.001 \pm 0.000$ & $0.011 \pm 0.003$ & $0.022 \pm 0.003$ & $0.237 \pm 0.031$ & $0.200 \pm 0.014$ & $0.214 \pm 0.007$ \\
\bottomrule
\end{tabular}
\end{table*}

\begin{table}[!htbp]
\centering
\scriptsize
\setlength{\tabcolsep}{4pt}
\caption{Validation accuracy (\%) under different bin counts for CIFAR-10 feature-and-label noise.}
\label{tab:pid_measurement_frequency_bins_accuracy}
\begin{tabular}{lcccccc}
\toprule
\multicolumn{1}{c}{Setting} & \multicolumn{3}{c}{FedPID$_F$} & \multicolumn{3}{c}{FedPID$_R$} \\
\cmidrule(lr){2-4}\cmidrule(lr){5-7}
& 2 bins & 4 bins & 8 bins & 2 bins & 4 bins & 8 bins \\
\midrule
Feature + Label Noise & $85.46 \pm 0.34$ & $84.00 \pm 0.33$ & $83.08 \pm 0.27$ & $84.43 \pm 0.67$ & $82.16 \pm 1.02$ & $80.18 \pm 0.18$ \\
\bottomrule
\end{tabular}%
\end{table}

\FloatBarrier
\begin{table}[!htbp]
\centering
\scriptsize
\setlength{\tabcolsep}{4pt}
\caption{Validation accuracy (\%) under different PID atom coefficients across CIFAR-10 settings.}
\label{tab:pid_measurement_frequency_coefficients_accuracy}
\begin{adjustbox}{max width=\textwidth}
\begin{tabular}{lcccccccc}
\toprule
\multicolumn{1}{c}{Setting}
& \multicolumn{4}{c}{FedPID$_F$}
& \multicolumn{4}{c}{FedPID$_R$} \\
\cmidrule(lr){2-5}\cmidrule(lr){6-9}
& $(1, 0.15, 0.15)$
& $(1, 0.5, 0.5)$
& $(1, 1, 0)$
& $(1, 0, 1)$
& $(1, 0.15, 0.15)$
& $(1, 0.5, 0.5)$
& $(1, 1, 0)$
& $(1, 0, 1)$ \\
\midrule
Feature + Label Noise & $84.00 \pm 0.33$ & $80.88 \pm 0.22$ & $79.67 \pm 1.11$ & $83.48 \pm 0.13$ & $82.16 \pm 1.02$ & $79.32 \pm 0.79$ & $78.44 \pm 0.35$ & $82.56 \pm 0.19$ \\
Non-IID & $70.43 \pm 0.42$ & $71.67 \pm 0.34$ & $72.01 \pm 0.29$ & $70.04 \pm 0.82$ & $69.97 \pm 0.45$ & $71.97 \pm 0.19$ & $72.41 \pm 0.41$ & $70.74 \pm 0.20$ \\
\bottomrule
\end{tabular}
\end{adjustbox}
\end{table}

\noindent\textbf{Coefficient selection.}
For contribution-evaluation comparisons, we use $(\alpha,\beta,\gamma)=(1,0.15,0.15)$ as a fixed heuristic that gives greater weight to information unique to a client, because this term captures predictive information about the target available from that client individually but not from its peers alone. For downstream aggregation, we select the scalarisation coefficients using validation performance. Table~\ref{tab:pid_measurement_frequency_coefficients_accuracy} compares four choices of $(\alpha,\beta,\gamma)$, corresponding to the weights on unique, redundant, and synergistic information. In each class-conditioned two-source PID, $(1,1,0)$ gives the mutual information (MI), $U_k^{(c)}+R^{(c)}=I(Y^{(c)};Z_k^{(c)})$, while $(1,0,1)$ gives the conditional mutual information (CMI), $U_k^{(c)}+S^{(c)}=I(Y^{(c)};Z_k^{(c)}\mid Z_{-k}^{(c)})$. After class-prior aggregation, these become weighted sums of one-vs-rest marginal or conditional information terms, rather than a single multiclass mutual information. Under the feature-and-label-noise setting, the default choice $(1,0.15,0.15)$ achieves the best validation accuracy when using weights derived from PID scores measured at the first round, while larger weights on redundant or synergistic information reduce performance. This is expected because noisy clients can share corrupted or weakly useful information, so heavily rewarding shared atoms may overestimate their contribution. Under the non-IID setting, assigning full weight to unique and redundant information, $(1,1,0)$, gives the highest validation accuracy, especially under per-round recomputation. This reflects the different role of redundancy when clients contain reliable but uneven class support. Overall, the best scalar weighting depends on the heterogeneity type; since our main focus is contribution evaluation rather than exhaustive aggregation tuning, we treat coefficient selection as a limited sensitivity study, with Table~\ref{tab:pid_aggregation_accuracy} showing that this small grid already gives competitive downstream aggregation.

\end{document}